\documentclass[twoside]{article}

\usepackage[preprint]{aistats2027}
\usepackage{natbib}
\usepackage{amsmath,amssymb,amsthm,graphicx,booktabs,xcolor,url}
\usepackage[hidelinks]{hyperref}
\usepackage{algorithm,algorithmic}
\usepackage[preprint]{aistats2027}
\newtheorem{theorem}{Theorem}
\newtheorem{proposition}{Proposition}
\newtheorem{corollary}{Corollary}
\newtheorem{lemma}{Lemma}
\theoremstyle{definition}
\newtheorem{assumption}{Assumption}

\theoremstyle{remark}

\newcommand{\E}{\mathbb{E}}
\newcommand{\PR}{\mathbb{P}}
\newcommand{\FDR}{\mathrm{FDR}}
\newcommand{\FDP}{\mathrm{FDP}}

\newcommand{\BhBufViolLocal}{29}

\newcommand{\BhDetLocal}{0.60}

\newcommand{\BhDetLocalContamTwenty}{0.18}

\newcommand{\BhRegFDRMeanLocal}{0.228}

\newcommand{\BhRegViolLocal}{31}
\newcommand{\BhRegViolLocalAllSeeds}{100}

\newcommand{\BhRegViolLocalContamTwenty}{0}

\newcommand{\BhRegViolVit}{25}

\newcommand{\BtadEmptyMasks}{10}

\newcommand{\BtadEmptyOf}{41}
\newcommand{\BtadEmptyProduct}{03}

\newcommand{\ByBufViolLocal}{6}

\newcommand{\ByDetLocal}{0.42}

\newcommand{\ByRegViolLocal}{7}
\newcommand{\ByRegViolLocalAllSeeds}{15}

\newcommand{\ByRegViolLocalNHundred}{6}
\newcommand{\ByRegViolLocalNTwenty}{12}

\newcommand{\DiagAboveOne}{50}
\newcommand{\DiagAboveOneBufOK}{45}

\newcommand{\DiagAtMostOneBufViol}{0}

\newcommand{\DiagBtadMedian}{33.5}
\newcommand{\DiagBtadMin}{7.0}

\newcommand{\DiagDINOvTwoMedian}{2.14}

\newcommand{\DiagPaDiMMedian}{1.24}

\newcommand{\DiagPatchCoreMedian}{2.36}

\newcommand{\ExBufFDRMean}{0.05}

\newcommand{\ExBufViolLocal}{2}

\newcommand{\ExDetLocal}{0.41}

\newcommand{\ExDetLocalContamTwenty}{0.08}

\newcommand{\ExDetLocalNHundred}{0.40}
\newcommand{\ExDetLocalNTwenty}{0.41}

\newcommand{\ExFaViol}{0}

\newcommand{\ExFrontDetLocalFront}{0.41}

\newcommand{\ExFrontRegViolLocalFront}{1}
\newcommand{\ExOverOracleMedian}{76\%}

\newcommand{\ExRegFDRMeanLocal}{0.035}
\newcommand{\ExRegFDRSeLocal}{0.005}

\newcommand{\ExRegViolLocal}{1}
\newcommand{\ExRegViolLocalAllSeeds}{2}
\newcommand{\ExRegViolLocalBtad}{12}

\newcommand{\ExRegViolLocalContamTwenty}{0}
\newcommand{\ExRegViolLocalNFifty}{0}
\newcommand{\ExRegViolLocalNHundred}{0}
\newcommand{\ExRegViolLocalNTwenty}{1}

\newcommand{\ExRegViolVit}{7}

\newcommand{\ExStrictFDR}{0.32}

\newcommand{\ExZeroDet}{4}

\newcommand{\FarDINOvTwo}{0.25}

\newcommand{\FarPatchCore}{0.06}
\newcommand{\FixDetLocalFront}{0.44}
\newcommand{\FixFaViolLocalFront}{2}
\newcommand{\FixRegViolLocalFront}{2}

\newcommand{\HybDetLocal}{0.50}

\newcommand{\HybRegViolLocal}{3}

\newcommand{\MaxBufViolLocal}{15}

\newcommand{\MaxDetLocal}{0.57}

\newcommand{\MaxDetLocalContamTwenty}{0.25}

\newcommand{\MaxFivePctDetLocalFront}{0.50}

\newcommand{\MaxFivePctRegViolLocalFront}{1}

\newcommand{\MaxRegFDRMeanLocal}{0.121}

\newcommand{\MaxRegViolLocal}{19}
\newcommand{\MaxRegViolLocalAllSeeds}{52}

\newcommand{\MaxRegViolLocalContamTwenty}{1}

\newcommand{\MaxRegViolVit}{21}

\newcommand{\NCalMax}{529}

\newcommand{\NCalMin}{25}

\newcommand{\NumCategories}{27}

\newcommand{\NumCells}{81}
\newcommand{\NumCellsLocal}{54}
\newcommand{\NumCellsLocalAllSeeds}{162}
\newcommand{\NumCellsLocalBtad}{18}

\newcommand{\NumCellsLocalContamTwenty}{54}
\newcommand{\NumCellsLocalFront}{54}

\newcommand{\NumCellsLocalNTwenty}{54}

\newcommand{\NumCellsVit}{27}

\newcommand{\NumDetectors}{3}

\newcommand{\NumResplits}{40}

\newcommand{\OrBufFDRMean}{0.11}

\newcommand{\OrRegViolLocalBtad}{12}

\newcommand{\OrStrictFDR}{0.45}

\newcommand{\PctFourNinesDetLocalFront}{0.48}

\newcommand{\PctFourNinesRegViolLocalFront}{1}

\newcommand{\PlBufViolLocal}{21}

\newcommand{\PlRegViolLocal}{34}

\newcommand{\ScorePeakGB}{5.6}
\newcommand{\ScoreSecMax}{152}
\newcommand{\ScoreSecMin}{4}
\newcommand{\TfourBarrier}{804}
\newcommand{\TfourExceedMin}{1.00}
\newcommand{\TfourPerlocSmall}{0.00}
\newcommand{\ToneBHTPR}{0.85}
\newcommand{\ToneBYTPR}{0.68}
\newcommand{\ToneExFAMax}{0.055}
\newcommand{\ToneExFDRMax}{0.037}
\newcommand{\ToneExTPR}{0.74}
\newcommand{\ToneMaxTPR}{0.74}
\newcommand{\TthreeDetNine}{0.18}
\newcommand{\TthreeDetTen}{1.00}
\newcommand{\TthreeLambda}{20}
\newcommand{\TthreeLimit}{9}
\newcommand{\TthreeMaxFDR}{0.091}
\newcommand{\TthreeThrFourHundred}{9.23}
\newcommand{\TtwoBHfirst}{0.65}
\newcommand{\TtwoBHlast}{0.98}
\newcommand{\TtwoBYMax}{0.011}
\newcommand{\TtwoExceedMax}{0.011}
\newcommand{\TtwoNfirst}{20}
\newcommand{\TtwoNlast}{5{,}000}
\newcommand{\TtwoReps}{2{,}000}

\begin{document}

\runningtitle{EXCEED: False Discovery Control for Anomaly Localization}


\twocolumn[

\aistatstitle{EXCEED: Distribution-Free False Discovery Control for Anomaly Localization from Nominal Images Only}

\aistatsauthor{ Salim Khazem }

\aistatsaddress{ Talan Research Center, Paris, France } ]

\begin{abstract}
Anomaly segmentation systems identify image regions whose anomaly score exceeds a threshold. In one-class inspection, thresholds must be calibrated without defective examples, leaving the false discovery rate (FDR) of flagged locations typically uncontrolled. We study distribution-free FDR control for anomaly localisation using only $n$ nominal calibration images, when image units are arbitrarily dependent and nominal score distributions vary across locations. We first show that the two natural conformal approaches fail. Location-wise conformal p-values suffer a resolution barrier: the Benjamini-Hochberg procedure cannot flag fewer than $m/(\alpha(n+1))$ of $m$ units. Conversely, pooling p-values across locations can yield FDR approaching one on nominal images as $n$ grows. To address these limitations, we introduce EXCEED, a localisation procedure based on compound e-values. EXCEED converts exceedance counts of calibration images, pixels, or connected regions into e-values by splitting an image-level conformal e-value across units. Under image exchangeability and a null-dominance condition, e-BH controls the FDR of flagged regions, and of flagged pixels beyond a detector-dependent influence radius, in finite samples and under arbitrary spatial dependence. The guarantee remains valid under calibration contamination that only increases exceedance mass and implies image-level false-alarm control. We further establish a localisation boundary: when defect exceedances are indistinguishable from nominal exceedances, no FDR-controlling procedure can reliably localise defects producing fewer than $\lambda(1-\alpha)/\alpha$ exceedances, where $\lambda$ is the nominal exceedance count. EXCEED asymptotically attains this boundary. Across all 27 categories of MVTec AD and VisA using three frozen-feature detectors, EXCEED exceeded the target region-level FDR in 1 of 54 category-detector cells with local detectors, compared with 19 for the max-nominal rule and 31 for pooled BH. Code is provided in \url{https://github.com/salimkhazem/Exceed.git}.
\end{abstract}

\section{Introduction}\label{sec:intro}

Visual inspection systems increasingly rely on one-class anomaly detectors: a scorer is fitted on images of defect-free (nominal) products and assigns every pixel an anomaly score. Similar localization demands arise across real-world inspection domains, from environmental monitoring of surface debris \citep{batista2024potato} to industrial X-ray CT scanning of internal material defects \citep{khazem2023xray,khazem2023knots}. To act on a score map, an operator must turn it into a mask by thresholding, and the threshold decides what the operator will be asked to inspect. In the one-class setting the threshold has to be chosen without any defective example. Common practice either tunes it on labelled defects, for instance by maximising pixel F1 on a validation set \citep{akcay2022anomalib}, or sets it from anomaly-free images. The MVTec AD benchmark raises the threshold until no region larger than a chosen area remains on anomaly-free validation images, and its authors note how hard it is to find a good threshold from such images alone \citep{bergmann2019mvtec}. Labelled defects are rarely available before deployment. Nominal-image heuristics make no statement about the quantity an operator cares about: the fraction of flagged locations that are actually defective.

We study thresholds that control the false discovery rate (FDR) of the flagged units \citep{benjamini1995}, using only $n$ nominal calibration images. Three features of the problem make standard tools inapplicable. First, units within an image are strongly and arbitrarily dependent, and their nominal score distributions depend on location (object edges, texture, illumination), so pixels are not exchangeable. Second, only images are plausibly exchangeable, so there are $n+1$ exchangeable objects but $m\gg n$ hypotheses per image. Third, detectors built on patch features spread the effect of a defect over its neighbourhood, so pixels next to a defect are not nominal even when they are not defective.

\begin{figure*}[t]
\centering
\includegraphics[width=\textwidth]{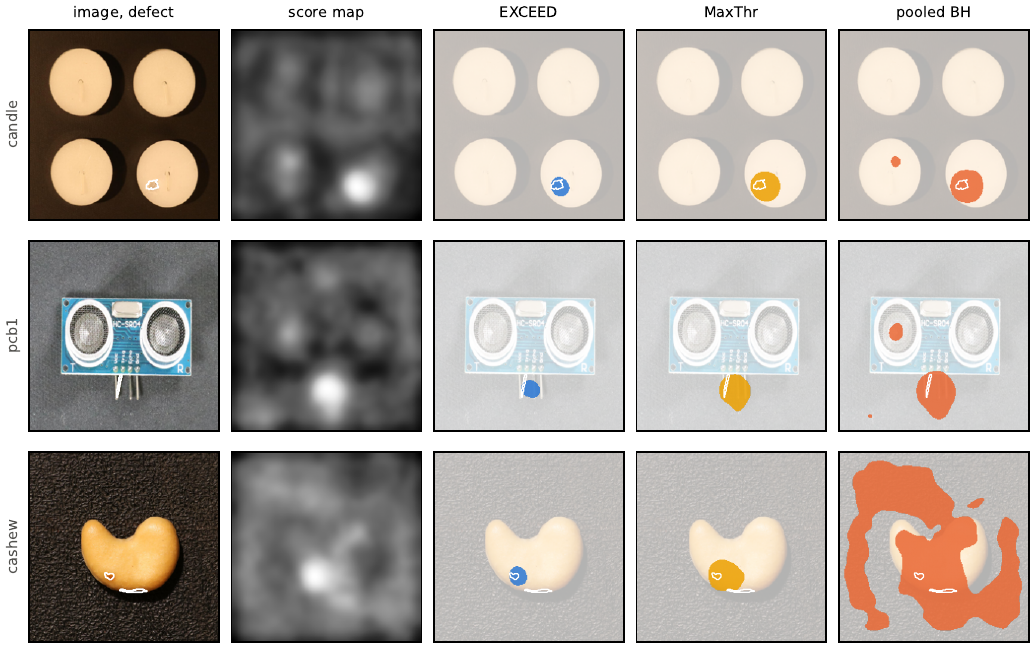}
\caption{Flagged regions at $\alpha=0.1$ on VisA test images (PatchCore scores; defect outlined in white), for one fixed calibration draw. EXCEED flags the defect. The max-nominal rule (MaxThr)
flags the defect with a wider halo, and BH on pixel-pooled conformal p-values adds regions far from the defect. The rows were selected by a fixed rule, namely the first anomalous image in each category where EXCEED has no false region and a baseline has one. They illustrate the failure mode and are not representative of average performance; aggregate results are in Table~\ref{tab:main}.}
\label{fig:qual}
\end{figure*}

Our contributions are fourfold. \textbf{(i)} We show that the two natural conformal approaches to anomaly localisation fail in opposite directions: location-wise conformal p-values suffer a resolution barrier, whereas pooled p-values can yield FDR approaching one on nominal images. \textbf{(ii)} We introduce EXCEED, which constructs compound e-values from exceedance counts and provides finite-sample FDR control under image exchangeability, arbitrary spatial dependence, and a null-dominance condition. \textbf{(iii)} We establish a localisation boundary showing that no FDR-controlling procedure can reliably localise defects producing fewer than $\lambda(1-\alpha)/\alpha$ exceedances when defect and nominal exceedances are indistinguishable, and we show that EXCEED asymptotically attains this boundary. \textbf{(iv)} Experiments on synthetic data and on \NumCategories{} categories of MVTec AD and VisA with \NumDetectors{} detectors demonstrate substantially stronger FDR control than conformal and heuristic baselines while revealing fundamental limitations imposed by detector spillover and non-local responses.

\section{Related work}\label{sec:related}

\paragraph{Thresholds for anomaly maps.}
One-class anomaly segmentation methods such as PatchCore \citep{roth2022patchcore}, PaDiM \citep{defard2021padim} and nearest-neighbour search on self-supervised ViT features \citep{oquab2024dinov2} produce score maps. In parallel, parameter-efficient adaptation and prompting methods improve representations from frozen vision backbones for lightweight and cross-domain tasks \citep{khazem2026topolora,khazem2026msvp,khazem2026adaptertune,khazem2026mcrfm}, while test-time statistics transport and margin-consistency objectives target robust, calibrated scoring \citep{khazem2026adapting,khazem2026macs}. Benchmarks report threshold-free metrics such as AU-ROC and AU-PR \citep{zou2022visa}, or set the threshold on anomaly-free validation images \citep{bergmann2019mvtec}; libraries also offer thresholds that maximise F1 on labelled validation data \citep{akcay2022anomalib}. Close to our setting, a recent distribution-free rule controls the \emph{image-level} false-alarm rate from nominal images alone and evaluates spatial agreement against chance \citep{deng2026falsealarm}. Conformal p-values with BH control the FDR among flagged parts in multi-view inspection \citep{yan2026riskcontrolled}. Neither gives a guarantee on the locations flagged within an image. Per-pixel p-values from a model of nominal images, thresholded with an FDR correction, have been used for lesion detection \citep{akrami2021quantile}; their validity rests on that model. Fine-grained evaluation frameworks and structured or spectral diagnostics have similarly been explored to assess reliability in multimodal and reasoning models \citep{arnould2025byoeval,khazem2026thermodynamic}, and compact polygonal representations offer alternative structural summaries for classification \citep{khazem2025polygonet}.

\paragraph{Conformal and risk-controlling segmentation.}
Conformal risk control and related procedures bound pixel false-positive or false-negative rates, or produce inner/outer confidence masks \citep{angelopoulos2024crc,davenport2024conformal,mossina2025controlling,shen2025conformal}. They calibrate on images \emph{with} ground-truth masks, so their guarantees concern the labelled defect types. The tension between calibrating each pixel on $n$ images and pooling $nm$ pixels also arises for supervised coverage \citep{brunekreef2023kandinsky}. Beyond pixel segmentation, distribution-free false-accept and risk-control guarantees have also been developed for embedding-based verification \citep{khazem2026identities} and early-exit vision distillation \citep{khazem2026safekd}.

\paragraph{Conformal p-values, e-values and FDR.}
Conformal p-values sharing a calibration set are positively dependent, so BH controls the FDR for independent test points \citep{bates2023testing}. With empirical p-values from a null sample of size $n$, BH needs $n\gtrsim m/k$ to make $k$ discoveries, and no procedure does much better \citep{mary2022semisupervised}; the same $1/(n+1)$ floor causes zero discoveries in weighted
conformal detection \citep{hennhofer2026resolution}. Proposition~\ref{prop:barrier} is this floor applied to localisation. Pooled p-values are valid only on average over units, like compound p-values, for which BH can inflate the FDR by a factor of order $\log m$ under dependence \citep{barber2025compound,guo2008control}; Proposition~\ref{prop:pooled} shows that i.i.d.nominal images can realise this inflation. Conformal e-values \citep{vovk2025conformal} and their count-based variants \citep{ren2024derandomised,bashari2023derandomized} give FDR control under arbitrary dependence. Hierarchical conformal e-values handle units nested in exchangeable groups when units are exchangeable within groups \citep{lee2025hierarchical}; our construction needs no within-image exchangeability. EXCEED is an instance of compound e-values \citep{ignatiadis2024compound}, for which e-BH \citep{wang2022ebh} controls the FDR.

\paragraph{Spatial inference in neuroimaging.}
Permutation inference for brain images treats subjects, not voxels, as exchangeable. It controls the family-wise error with the maximum statistic \citep{nichols2002nonparametric}, the analogue of our max-nominal baseline, or bounds the true discovery proportion of clusters \citep{hemerik2019permutation}. Voxel-level FDR is ill-suited to smooth signals. This motivated topological FDR over clusters under a random-field model \citep{chumbley2009false}, and FDR over clusters defined in advance \citep{benjamini2007spatial}. Concurrently, regional partial-conjunction e-values with e-BH were proposed for anatomical regions \citep{he2026structure}. These methods permute subjects, assume a random-field model, or fix the regions in advance. EXCEED calibrates a single test image against nominal images and uses the test image's own connected components.

\section{Problem setting}
\label{sec:setting} 
A fixed scorer $S$ maps an image to scores $S(u)$ on a set $U$ of $m$ units (pixels, or cells of a fixed grid). The scorer is fitted on nominal images $D_{\mathrm{fit}}$, for instance through the memory bank of a nearest-neighbour detector. A disjoint nominal tuning split may be used to fix additional ingredients such as thresholds. We observe $n$ nominal calibration images $X_1,\ldots,X_n$ and a test image $X_0$ with unknown defect set $A\subseteq U$ ($A=\emptyset$ if $X_0$ is nominal). Let $S_j(u)$ denote the score of unit $u$ in image $j$, and define \[ N_j(t)=\#\{u\in U:S_j(u)\ge t\}, \] the number of units whose score exceeds threshold $t$. 

\subsection{Error rates} A localisation procedure outputs a flagged set $R\subseteq U$. Let \[ H_0 = U\setminus A \] denote the set of null units. The false discovery proportion is \[ \FDP = \frac{|R\cap H_0|} {\max(|R|,1)}, \] with corresponding false discovery rate \[ \FDR=\E[\FDP]. \] The expectation is taken over the test image and the calibration draw, conditional on the fitted scorer. Modern anomaly detectors often spread elevated scores beyond the annotated defect region. To account for this behaviour, we also consider a buffered error criterion. Let $D_r(A)$ denote the radius-$r$ neighbourhood of $A$ and define \[ H_0^r = U\setminus D_r(A). \] The buffered false discovery rate is \[ \FDR_r = \E\!\left[ \frac{|R\cap H_0^r|} {\max(|R|,1)} \right]. \] Thus, a flagged unit is counted as false only if it lies farther than $r$ from every defective unit. Finally, we consider a region-level notion of error. Let the connected components of $R$ be the predicted anomalous regions. The region-level FDP is the fraction of predicted regions that do not intersect $D_r(A)$, and the region-level FDR is its expectation. When $r=0$, a predicted region is counted as correct whenever it intersects the defect itself. When $A=\emptyset$, every flagged unit and every flagged region constitute a false discovery. Consequently, control of any of the above criteria also controls the image-level false-alarm probability. 

\subsection{Assumptions} All guarantees are conditional on the fitted scorer and the nominal training set $D_{\mathrm{fit}}$. 
\begin{assumption}[Image exchangeability] 
\label{as:exch-main} 
If the test image $X_0$ is nominal, then $(X_0,X_1,\ldots,X_n)$ is exchangeable. 
\end{assumption} 

\begin{assumption}[Null dominance] 
\label{as:dom-main} The calibration images are i.i.d.\ nominal, $(X_0,A)$ is independent of them, and the null mass of the test image outside the defect is stochastically dominated by the mass of an independent nominal image. For buffered guarantees, the same condition holds with $H_0$ replaced by $H_0^r$. 
\end{assumption} 

Assumption~\ref{as:dom-main} formalises the idea that a defect does not make distant null locations appear more anomalous than those of a nominal image. It holds when the defect modifies only pixels inside $A$ and each score depends only on pixels within a finite receptive field around its location. It may fail for strongly non-local scorers whose features mix information across the entire image. We return to this issue empirically in Section~\ref{sec:experiments}. Importantly, we make no assumptions on within-image dependence or on how nominal score distributions vary across locations.

\section{Why pixel-level conformal inference fails}\label{sec:failures}

Conformal inference gives p-values from exchangeable calibration data \citep{vovk2005algorithmic,bates2023testing}. Here only images are exchangeable, and two natural ways of turning that into pixel p-values fail in opposite directions.

\paragraph{Location-wise p-values are powerless.}
Comparing a unit with the same location in the calibration images, $p(u)=(1+\#\{i:S_i(u)\ge S_0(u)\})/(n+1)$, gives valid p-values under Assumption~\ref{as:exch-main}, whatever the location effects. They cannot fall below $1/(n+1)$.

\begin{proposition}[Resolution barrier]\label{prop:barrier}
BH at level $\alpha$ applied to location-wise conformal p-values rejects either nothing or at least 
$\lceil m/(\alpha(n+1))\rceil$ units. The same holds for e-BH with any e-values bounded by $n+1$.
\end{proposition}

This is the resolution floor of empirical p-values \citep{mary2022semisupervised}, applied to localisation. With $m=256^2$ pixels, $n=100$ and $\alpha=0.1$, a defect can only be flagged together with at least $6{,}489$ pixels (about $10\%$ of the image). Small defects are therefore either missed or flagged with a large false proportion.

\paragraph{Pixel-pooled p-values are invalid for BH.}
Pooling all $nm$ calibration pixels gives $p(u)=(1+C(S_0(u)))/(nm+1)$ with $C(s)=\sum_iN_i(s)$. BH then rejects the superlevel set $\{S_0\ge\hat s\}$, where $\hat s$ is the smallest test score satisfying (nothing if none does)
\begin{equation}\label{eq:pooled}
\alpha N_0(s)\,(nm+1)/m\;\ge\;1+C(s).
\end{equation}
Pooled BH is therefore a comparison of exceedance counts, carried out at a level $\hat s$ chosen after looking at the test image.

\begin{proposition}[Pooled BH can fail]\label{prop:pooled}
For every $\alpha\in(0,1)$ there are i.i.d.\ nominal image laws (with $m$ large enough, e.g.\
$m\ge2^{20}$ at $\alpha=0.1$) under which the pooled p-value of a uniformly random unit is asymptotically valid, yet the FDR of pooled BH on nominal test images, drawn independently of the calibration images, tends to one as $n\to\infty$.
\end{proposition}

In the construction, each image carries a ``hot'' set whose score increases as its size decreases. The hot units of a nominal test image all share a p-value close to their population tail probability, which is small relative to $\alpha h_0/m$ for $h_0$ hot units, so BH rejects them in every image. The failure comes from dependence inside an image, which breaks the positive
regression dependence BH needs \citep{benjamini2001}, not from invalid p-values. Pooled p-values are valid on average over units, like compound p-values, for which BH can inflate the FDR by a factor of order $\log m$ \citep{barber2025compound}; the construction realises inflation of this order. On nominal test images the Benjamini--Yekutieli correction remains asymptotically valid, at the
price of a factor $\sum_{k\le m}1/k\approx\ln m$. Proofs are in Appendix~\ref{app:proofs}. Section~\ref{sec:experiments}
checks both statements numerically, including at $m=256^2$, below the range covered by the proof.

\section{EXCEED: exceedance e-values}\label{sec:method}

Fix nonnegative functions $g_u$, chosen using $D_{\mathrm{fit}}$ only. They may differ across units, e.g.\ after per-location standardisation. Define the \emph{mass} of image $j$ as $G_j=\sum_{u}g_u(S_j(u))$, let $C=\sum_{i=1}^nG_i$, and assign to each test unit
\begin{equation}\label{eq:exceed}
e(u)=\frac{(n+1)\,m\,g_u(S_0(u))}{G_0+C},\qquad 0/0:=0.
\end{equation}
The default is $g_u(s)=\mathbf 1\{s\ge t\}$ with a threshold $t$ fixed on the tuning split. Then $G_j=N_j(t)$, and every exceedance receives $(n+1)m/(N_0(t)+C(t))$. The \emph{null mass} in Assumption~\ref{as:dom-main} is $G_0^{H_0}=\sum_{u\in H_0}g_u(S_0(u))$.

\begin{theorem}[FDR control]\label{thm:main}
Under Assumption~\ref{as:exch-main} for nominal $X_0$, or Assumption~\ref{as:dom-main} in general, $\E\big[\sum_{u\in H_0}e(u)\big]\le m$: the $e(u)$ are compound e-values. Hence the e-BH procedure (reject the $k^\star$ largest e-values, $k^\star=\max\{k:e_{(k)}\ge m/(\alpha k)\}$) has $\FDR\le\alpha$, whatever the dependence between units. The same holds for $\FDR_r$ under the
buffered assumption; for the pooled family when e-BH is applied jointly to a batch of test images; and for any convex combination of e-vectors built from functions $g$ that each satisfy the assumptions.
\end{theorem}

The key step is that the mass shares $G_j/\sum_{k=0}^nG_k$ of $n+1$ exchangeable images each have expectation at most $1/(n+1)$. Dominance transfers this bound to the null mass of a defective image (Appendix~\ref{app:proofs}). The unit-level scores enter only through the \emph{shares} $g_u(S_0(u))/G_0$. Validity therefore never compares units with each other, which is what makes
arbitrary location effects and within-image dependence harmless.

Summed over units, $\sum_ue(u)/m=(n+1)G_0/(G_0+C)$ is the conformal e-value of \citet{vovk2025conformal} for the statistic $G$, and the bound above is its validity. With one threshold, EXCEED is the image-level counterpart of the count-based e-values of
\citet{ren2024derandomised} and \citet{bashari2023derandomized}. The new ingredients are the split of this image-level e-value across units by mass shares, which yields compound e-values for e-BH, and the dominance condition, which carries validity from nominal to defective images.

\begin{corollary}\label{cor:image}
(i) e-BH flags something only if $\sum_ue(u)/m\ge1/\alpha$, so a nominal image is flagged with probability at most $\alpha$.
(ii) If calibration images contain defects that only add mass, validity is preserved. (iii) With one threshold, e-BH flags every exceedance iff $\alpha(n+1)N_0(t)\ge N_0(t)+C(t)$, and nothing otherwise; this requires $\alpha(n+1)\ge1$.
\end{corollary}

Comparing Corollary~\ref{cor:image}(iii) with \eqref{eq:pooled} shows that EXCEED differs from pooled BH in two places. The level is fixed in advance, and the test image's own exceedances are counted as potential nulls. Averages of single-level e-vectors over thresholds $t_{(1)}<\dots<t_{(K)}$ remain valid when dominance holds at each $t_{(j)}$ (Theorem~\ref{thm:main}). e-BH then flags a superlevel set at one of the $t_{(j)}$, in closed form (Appendix~\ref{app:proofs}).

\paragraph{Regions.}
Replacing pixel counts by the number $K_j$ of connected components of $\{S_j\ge t\}$ gives a region-level rule. It flags all components of the test image iff $\alpha(n+1)K_0\ge K_0+\sum_iK_i$. Under dominance of the number of components that miss the (dilated) defect, it controls the region-level FDR by the same argument (Appendix~\ref{app:proofs}). Components are attractive for
inspection, because a defect's halo usually stays attached to the defect's own component.

\paragraph{Relation to the max-nominal rule.}
Flagging $\{S_0\ge t_\alpha\}$, where $t_\alpha$ is the $\lceil(1-\alpha)(n+1)\rceil$-th smallest calibration maximum, controls the probability that any null unit is flagged when the null maximum of a test image is dominated by a nominal maximum (implied by
Assumption~\ref{as:dom-main} at every threshold). It therefore also controls the FDR. EXCEED targets the FDR directly: it can
flag at a threshold that nominal images sometimes exceed, provided the test image's exceedances outnumber them by the factor in Corollary~\ref{cor:image}(iii). The two rules are complementary. Their union, each run at $\alpha/2$, is valid when both dominance conditions hold, because the FDP of a union is at most the sum of the FDPs.

\paragraph{Recipe.} The procedure consists of four steps: \textbf{(i)} fit the scorer on nominal training images; \textbf{(ii)} select a threshold $t$ on a tuning set; \textbf{(iii)} count exceedances on the calibration images; and \textbf{(iv)} compute \eqref{eq:exceed} and apply e-BH at test time. After scoring, the computational cost is $O(nm)$ for calibration counting and $O(m)$ per test image.

\section{A localisation boundary}\label{sec:limits}

How large must a defect be to be flagged with FDR at most $\alpha$? Fix a threshold $t$ and suppose nominal images have $\lambda$ exceedances of $t$. If the defect's own exceedances cannot be told apart from nominal ones, flagging is a bet on the whole exceedance set.

\begin{theorem}[Localisation boundary]\label{thm:boundary}
Suppose every nominal image has exactly $\lambda\ge1$ exceedances of $t$, and the test image has $\lambda$ null and $a$ defect exceedances. Suppose also that, given all observed scores, the defect units form a uniformly random $a$-subset of the test image's exceedances (call this model $\mathcal M(\lambda,a)$). 
\begin{enumerate}
\item[(a)] Any procedure $R$, computed from the scores and independent randomisation, with $\FDR\le\alpha$ satisfies  $\PR(R\ne\emptyset)\le\alpha(\lambda+a)/\lambda$. Flagging with probability one therefore requires $a\ge\lambda(1-\alpha)/\alpha$.
\item[(b)] If $\alpha(n+1)>1$, single-level EXCEED flags all exceedances iff $a\ge a_n=\lambda(1-\alpha)(n+1)/(\alpha(n+1)-1)$, and nothing otherwise. Moreover $a_n\downarrow\lambda(1-\alpha)/\alpha$ as $n\to\infty$.
\end{enumerate}
\end{theorem}

Part (a) is a local-fdr argument \citep{sun2007oracle}. Given the data, each flagged exceedance is null with probability $\lambda/(\lambda+a)$, so $\E[\FDP\mid R\ne\emptyset]\ge\lambda/(\lambda+a)$. In $\mathcal M(\lambda,a)$, $a_n$ therefore converges to the minimal count for reliable localisation. When $n$ is small, the finite-sample price is the factor $(n+1)/(n+1-1/\alpha)$. If defect exceedances can be told apart from nominal ones, for instance by scores beyond the nominal range, the boundary does not apply.

The boundary turns threshold selection into a design choice. Raising $t$ lowers the nominal exceedance count $\lambda(t)$, and with it the smallest reliably detectable defect $\lambda(t)(1-\alpha)/\alpha$. It also removes defect pixels whose scores fall below $t$. On the tuning split one can choose the lowest $t$ for which $\lambda(t)$ is small enough for the defect sizes that matter. In our experiments, the ``design'' rule is the lowest tuning threshold whose mean number of connected components per tuning image is at most $\alpha/2$ (Table~\ref{tab:allrules}).

\section{Experiments}\label{sec:experiments}

We ask three questions: \textbf{(Q1)} do the failure modes of Section~\ref{sec:failures} and the boundary of Section~\ref{sec:limits} appear as predicted? \textbf{(Q2)} on real detectors, which thresholding rules keep localisation FDR at the nominal level, and at what cost in detection? \textbf{(Q3)} where does null dominance fail? All numbers below are generated from logged runs. Code, configurations and raw records are in the supplement.

\subsection{Synthetic fields with known ground truth}

\begin{figure*}[t]
\centering
\includegraphics[width=\textwidth]{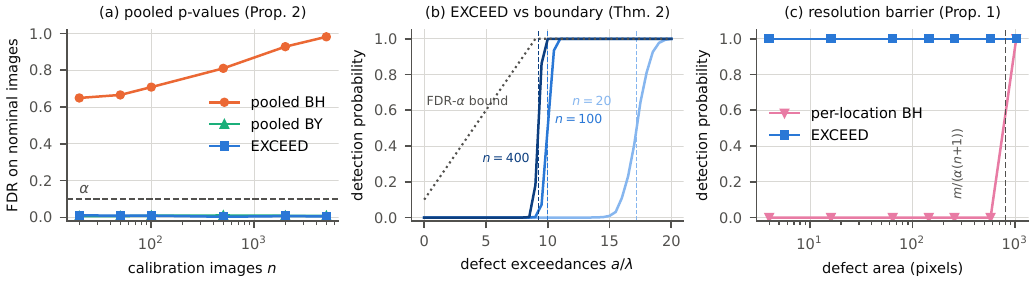}
\caption{Synthetic checks of the theory ($\alpha=0.1$).
(a) Pooled-p BH on nominal images drawn from the intensity--extent law: its FDR grows with $n$;
EXCEED and pooled BY stay below $\alpha$.
(b) Detection of single-level EXCEED against defect exceedances $a/\lambda$; dashed lines mark the
predicted $a_n/\lambda$, and the dotted line is the upper bound for any FDR-$\alpha$ rule
(Theorem~\ref{thm:boundary}).
(c) Per-location BH cannot flag defects smaller than $m/(\alpha(n+1))$ pixels.}
\label{fig:toy}
\end{figure*}

Figure~\ref{fig:toy} tests Propositions~\ref{prop:barrier}--\ref{prop:pooled} and
Theorem~\ref{thm:boundary} at $\alpha=0.1$.

\paragraph{Pooled p-values (Prop.~\ref{prop:pooled}).} We use the intensity--extent law with $m=256^2$ units ($\TtwoReps$ replicates per point). As $n$ grows from $\TtwoNfirst$ to $\TtwoNlast$ calibration images, the FDR of pooled BH on nominal images rises from $\TtwoBHfirst$ to $\TtwoBHlast$. EXCEED stays at or below $\TtwoExceedMax$ and pooled BY at or
below $\TtwoBYMax$ (panel a).
\paragraph{Localisation boundary (Thm.~\ref{thm:boundary}).} Nominal exceedance counts are Poisson with mean $\lambda=\TthreeLambda$. With $n=400$, EXCEED's detection jumps from $\TthreeDetNine$ at $a/\lambda=9$ to $\TthreeDetTen$ at $a/\lambda=10$. The predicted threshold is $a_n/\lambda=\TthreeThrFourHundred$, with limit $(1-\alpha)/\alpha=\TthreeLimit$. The
realised FDR never exceeds $\TthreeMaxFDR$ (panel b).
\paragraph{Resolution barrier (Prop.~\ref{prop:barrier}).} For strong defects smaller than the barrier of $\TfourBarrier$ pixels, the detection rate of per-location BH was at most $\TfourPerlocSmall$, and that of EXCEED at least $\TfourExceedMin$ (panel c).
\paragraph{Benign heterogeneous fields} with location effects and brightness shifts (Appendix~\ref{app:experiments}). All EXCEED variants kept FDR at most $\ToneExFDRMax$ and nominal false alarms at most $\ToneExFAMax$. At defect amplitude $5$, EXCEED's TPR was $\ToneExTPR$, against $\ToneMaxTPR$ for the max-nominal rule, $\ToneBYTPR$ for pooled BY and $\ToneBHTPR$ for pooled BH, which happens to be near-valid on these fields but is not guaranteed to be.

\subsection{Industrial anomaly segmentation}

\paragraph{Protocol.}
We use all \NumCategories{} categories of MVTec AD and VisA and three training-free detectors fitted on a nominal fit split: a PatchCore-style nearest-neighbour detector on WideResNet-50 features, nearest-neighbour search on DINOv2 ViT-B/14 patch tokens, and a PaDiM-style per-location Gaussian on ResNet-18 features. Per category, nominal images (official train and test) are pooled. A fit split ($40\%$, at most $200$ images) and a tuning split ($10\%$) are drawn once. The rest is re-split $\NumResplits$ times into calibration images and held-out nominal test images; anomalous images are always test images. Maps are $256\times256$.

EXCEED uses a single threshold at the largest tuning score, with pixel counts (EXCEED) or region counts (EXCEED-R). Baselines are the max-nominal rule (MaxThr), which controls the image-level family-wise error; pooled BH and pooled BY; per-location BH; the hybrid rule of Section~\ref{sec:method}; and the pixel-F1-optimal threshold computed on the test labels (oracle, for reference). Percentile thresholds, CRC and further EXCEED variants are in Appendix~\ref{app:experiments}. On anomalous images we report region-level FDR and buffered pixel FDR ($r=24$ pixels: three feature strides for PatchCore and DINOv2, six for PaDiM) and the fraction of ground-truth defect components hit; on held-out nominal images, the false-alarm rate. A category counts as a \emph{significant violation} if the realised FDR minus $1.645$ standard errors, taken over test images, exceeds $\alpha$. This protocol was fixed before the final run. Experiments designed afterwards are reported in Appendix~\ref{app:experiments}: a third fit seed, calibration sizes $n\in\{20,50,100\}$, contaminated calibration sets, a validity--power frontier and the BTAD benchmark.

\begin{table*}[t]
\centering
\footnotesize
\setlength{\tabcolsep}{2.4pt}
% generated by paper/build_evidence.py -- do not edit
\begin{tabular}{llcccccccc}
\toprule
& & EXCEED & EXCEED-R & Hybrid & MaxThr & pooled BH & pooled BY & loc.\ BH & oracle$^\dagger$ \\
\midrule
VisA & PatchCore & 0/12\,(.29) & 0/12\,(.30) & 2/12\,(.43) & 6/12\,(.51) & 6/12\,(.55) & 0/12\,(.31) & 9/12\,(.45) & 2/12\,(.24) \\
 & DINOv2 & 0/12\,(.33) & 0/12\,(.34) & 3/12\,(.52) & 9/12\,(.61) & 10/12\,(.59) & 1/12\,(.30) & 8/12\,(.34) & 5/12\,(.50) \\
 & PaDiM & 0/12\,(.07) & 0/12\,(.08) & 1/12\,(.13) & 8/12\,(.21) & 4/12\,(.24) & 0/12\,(.07) & 4/12\,(.12) & 11/12\,(.29) \\
\midrule
MVTec AD & PatchCore & 0/15\,(.75) & 0/15\,(.65) & 0/15\,(.84) & 4/15\,(.89) & 10/15\,(.87) & 2/15\,(.78) & 12/15\,(.60) & 1/15\,(.74) \\
 & DINOv2 & 7/15\,(.81) & 6/15\,(.71) & 8/15\,(.91) & 12/15\,(.95) & 15/15\,(.95) & 12/15\,(.87) & 13/15\,(.63) & 7/15\,(.85) \\
 & PaDiM & 1/15\,(.44) & 0/15\,(.35) & 0/15\,(.52) & 1/15\,(.58) & 11/15\,(.67) & 5/15\,(.45) & 9/15\,(.28) & 11/15\,(.86) \\
\bottomrule
\end{tabular}

\caption{Significant violations of region-level FDR at $\alpha=0.1$, as (number of categories)
/ (categories evaluated), with mean defect-level detection rate in parentheses. Region-level
FDPs of rules whose threshold varies with the calibration draw use 5 of the $\NumResplits$
re-splits, and per-location BH uses 2 (Appendix~\ref{app:experiments}).
$^\dagger$Uses test labels; reference only.}
\label{tab:main}
\end{table*}

\section{Results}

\paragraph{Nominal false alarms.} EXCEED's false-alarm rate on held-out nominal images significantly exceeded $\alpha$ in $\ExFaViol$ of $\NumCells$ cells, consistent with Corollary~\ref{cor:image}. 

\paragraph{Q1: Validity under local detectors.} For the local detectors (PatchCore and PaDiM; $\NumCellsLocal$ cells), EXCEED's region-level FDR significantly exceeded $\alpha$ in only $\ExRegViolLocal$ cells, and its buffered pixel FDR in $\ExBufViolLocal$ cells. Its mean realised region-level FDR was $\ExRegFDRMeanLocal$ (s.e. $\ExRegFDRSeLocal$ across cells), compared with $\MaxRegFDRMeanLocal$ for MaxThr and $\BhRegFDRMeanLocal$ for pooled BH. The corresponding region-level violation counts for MaxThr, pooled BH, pooled BY and per-location BH were $\MaxRegViolLocal$, $\BhRegViolLocal$, $\ByRegViolLocal$ and $\PlRegViolLocal$, respectively; their buffered violation counts were $\MaxBufViolLocal$, $\BhBufViolLocal$, $\ByBufViolLocal$ and $\PlBufViolLocal$.

\paragraph{Q2: Detection-validity trade-off.} Validity comes at a detection cost. With local detectors, EXCEED achieved mean defect-level detection $\ExDetLocal$, compared with $\MaxDetLocal$ for MaxThr and $\BhDetLocal$ for pooled BH. Its weakest performance occurred for PaDiM on VisA, and it failed to detect any defect in $\ExZeroDet$ of $\NumCells$ cells. The hybrid procedure, which is valid whenever both of its components are valid, produced $\HybRegViolLocal$ region-level violations and detection $\HybDetLocal$. Pooled BY achieved similar detection ($\ByDetLocal$) but incurred more violations ($\ByRegViolLocal$). Across all cells, EXCEED's median detection relative to the test-label oracle threshold was $\ExOverOracleMedian$. 

\paragraph{Strict pixel-level FDR.} The mean strict pixel FDR was $\ExStrictFDR$ for EXCEED and $\OrStrictFDR$ for the oracle threshold. Beyond the buffer radius ($r=24$), however, the corresponding buffered FDRs were only $\ExBufFDRMean$ and $\OrBufFDRMean$. Most false-positive pixels therefore lie in the score halo surrounding a defect, motivating the buffered and region-level targets. 

\paragraph{Robustness.} The main conclusions remained stable across perturbations (Appendix~\ref{app:experiments}). Across three fit seeds, EXCEED's region-level FDR significantly exceeded $\alpha$ in $\ExRegViolLocalAllSeeds$ of $\NumCellsLocalAllSeeds$ local-detector cells, compared with $\MaxRegViolLocalAllSeeds$ for MaxThr and $\BhRegViolLocalAllSeeds$ for pooled BH. With only $n=20$ calibration images, EXCEED violated the target in $\ExRegViolLocalNTwenty$ of $\NumCellsLocalNTwenty$ cells, whereas pooled BY violated it in $\ByRegViolLocalNTwenty$ cells. When $20\%$ of calibration images were contaminated with defective examples, EXCEED remained valid ($\ExRegViolLocalContamTwenty$ violations), as predicted by Corollary~\ref{cor:image}(ii), although detection decreased to $\ExDetLocalContamTwenty$. 

\paragraph{Validity--power frontier.} When operated at a stricter target level, MaxThr attained validity comparable to EXCEED. At level $0.05$, its violation count was $\MaxFivePctRegViolLocalFront$ of $\NumCellsLocalFront$ cells and its detection was $\MaxFivePctDetLocalFront$, compared with $\ExFrontRegViolLocalFront$ violations and detection $\ExFrontDetLocalFront$ for EXCEED at level $0.1$. Thus, EXCEED does not achieve higher detection at matched validity. Rather, it achieves validity at the requested level, whereas MaxThr requires a substantially stricter operating threshold. Both guarantees rely on dominance conditions that are only partially satisfied in these data, and EXCEED's empirical robustness appears partly due to its conservative default threshold. 

\paragraph{Q3: Failure of the dominance assumption.} With the DINOv2 detector, every nominal-calibrated rule that detected defects violated region-level FDR in several categories: EXCEED in $\ExRegViolVit$ of $\NumCellsVit$ cells, MaxThr in $\MaxRegViolVit$, and pooled BH in $\BhRegViolVit$. This behaviour is consistent with a non-local score response. In the influence diagnostic (Appendix~\ref{app:experiments}), pasting a patch into a tuning image raised DINOv2 scores beyond $64$ pixels by a median $\FarDINOvTwo$ of the image score range, compared with $\FarPatchCore$ for PatchCore. When a defect elevates scores throughout the image, null dominance fails and calibration on nominal images cannot account for this dependence. The same phenomenon appeared on BTAD, where defective images scored highly far beyond the annotated defect regions. There, every rule that detected defects, including the oracle threshold, exceeded the target level in most cells, and $\bar e_{24}$ was at least $\DiagBtadMin$ in every cell. 

\paragraph{Dominance diagnostic.} Dominance can be assessed using a small number of labelled defects. By the e-BH inequality used in the proof of Theorem~\ref{thm:main}, $\FDR_r \le \alpha \bar e_r$, where $\bar e_r$ denotes the mean null-part e-value (Appendix~\ref{app:proofs}). Under Assumption~\ref{as:dom-main}, $\bar e_r \le 1$. The estimated $\bar e_{24}$ had median $\DiagPatchCoreMedian$ for PatchCore, $\DiagDINOvTwoMedian$ for DINOv2, and $\DiagPaDiMMedian$ for PaDiM. It exceeded $1$ in $\DiagAboveOne$ of $\NumCells$ cells, yet EXCEED's buffered FDR remained within the target level in $\DiagAboveOneBufOK$ of those cells, indicating that the bound is conservative in practice. Among the cells with $\bar e_{24}\le1$, only $\DiagAtMostOneBufViol$ buffered violations were observed.

\section{Limitations}\label{sec:limitations} 
Our guarantees are marginal rather than conditional: they hold jointly over the test image and the random calibration sample, but not for a fixed calibration set or test image. The key null-dominance assumption concerns the anomaly scorer and cannot be verified from nominal images alone. Although its impact can be assessed via the diagnostic quantity $\bar e_r$, violations may lead to degraded FDR control, as observed for non-local ViT-based scorers. Strict pixel-level FDR is often unattainable for modern anomaly detectors because their scores spread beyond annotated defect boundaries. We therefore focus on region-level FDR and buffered pixel-level FDR, using a fixed influence radius $r$. Our analysis assumes exchangeability between calibration and deployment images. Distribution shifts in imaging conditions may invalidate the resulting guarantees. Finally, the empirical study considers three public industrial benchmarks and three training-free detectors. Additional evaluations on other datasets and detector families would further test the generality of the conclusions.

\section{Conclusion} 
We studied localisation-FDR control for image anomaly detection when only nominal images are available for calibration. EXCEED uses exceedance-based compound e-values to obtain finite-sample localisation guarantees under a null-dominance assumption on the anomaly scorer. The theory characterises both the validity conditions and the fundamental detection limits of nominal-only localisation-FDR control. Experiments on industrial anomaly-detection benchmarks show that the proposed guarantees are achievable for local detectors and fail precisely when the dominance assumption breaks down. These results show that rigorous localisation error control is feasible using only nominal calibration data and provide a practical path toward statistically interpretable anomaly localisation in industrial inspection.

%These results suggest that rigorous localisation error control is feasible without defective calibration data and provide a practical framework for deploying anomaly detectors with statistically interpretable localisation guarantees.

\bibliography{references}

% \subsubsection*{Acknowledgements}
% All acknowledgements go at the end of the paper, including thanks to reviewers who gave useful comments, to colleagues who contributed to the ideas, and to funding agencies and corporate sponsors that provided financial support.
% To preserve the anonymity, please include acknowledgements \emph{only} in the camera-ready papers. The acknowledgements do not count against the 9-page page limit in the camera-ready.

%%%%%%%%%%%%%%%%%%%%%%%%%%%%%%%%%%%%%%%%%%%%%%%%%%%%%%%%%%%%
\newpage

  % \item If you are using existing assets (e.g., code, data, models) or curating/releasing new assets, check if you include:
  % \begin{enumerate}
  %   \item Citations of the creator If your work uses existing assets. [Yes/No/Not Applicable]
  %   \item The license information of the assets, if applicable. [Yes/No/Not Applicable]
  %   \item New assets either in the supplemental material or as a URL, if applicable. [Yes/No/Not Applicable]
  %   \item Information about consent from data providers/curators. [Yes/No/Not Applicable]
  %   \item Discussion of sensible content if applicable, e.g., personally identifiable information or offensive content. [Yes/No/Not Applicable]
  % \end{enumerate}

  % \item If you used crowdsourcing or conducted research with human subjects, check if you include:
  % \begin{enumerate}
  %   \item The full text of instructions given to participants and screenshots. [Yes/No/Not Applicable]
  %   \item Descriptions of potential participant risks, with links to Institutional Review Board (IRB) approvals if applicable. [Yes/No/Not Applicable]
  %   \item The estimated hourly wage paid to participants and the total amount spent on participant compensation. [Yes/No/Not Applicable]
  % \end{enumerate}

\clearpage
\appendix
\thispagestyle{empty}

% Supplementary material: To improve readability, you must use a single-column format for the supplementary material.
\onecolumn
\aistatstitle{EXCEED: Supplementary Material}
\section{Proofs}\label{app:proofs}

\paragraph{Notation and setting.}
\begin{itemize}
\item $U$ is a fixed set of $m$ units (pixels, or cells of a fixed grid). $X_0$ is the test image
and $X_1,\dots,X_n$ are the calibration images.
\item Everything is conditional on the fitting data $D_{\mathrm{fit}}$ (memory bank and tuning
split). These fix the scorer $S:\text{image}\mapsto\mathbb{R}^U$ and nonnegative functions
$g_u:\mathbb{R}\to[0,\infty)$.
\item $S_j(u)$ is the score of unit $u$ in image $j$, $G_j=\sum_{u\in U} g_u(S_j(u))$ is the
mass of image $j$, and $C=\sum_{i=1}^n G_i$. The e-values are
\begin{equation}\label{eq:evalue}
e(u)=\frac{(n+1)\,m\,g_u(S_0(u))}{G_0+C},\qquad 0/0:=0 .
\end{equation}
\item For the threshold function $g_u(s)=\mathbf 1\{s\ge t\}$ we write $N_j(t)=G_j$ (the number
of exceedances) and $C(t)=\sum_i N_i(t)$.
\item The defect set of the test image is $A\subseteq U$ (random, possibly empty), and
$H_0=U\setminus A$ is the random set of null units.
\item For $r\ge0$, $D_r(A)$ is the set of units within distance $r$ of $A$, and
$H_0^r=U\setminus D_r(A)$.
\end{itemize}

\begin{assumption}[Image exchangeability; formal version of Assumption~\ref{as:exch-main}]\label{as:exch}
Conditionally on $D_{\mathrm{fit}}$, if $X_0$ is nominal then $(X_0,X_1,\dots,X_n)$ is
exchangeable.
\end{assumption}

\begin{assumption}[Null dominance; formal version of Assumption~\ref{as:dom-main}]\label{as:dom}
Conditionally on $D_{\mathrm{fit}}$, the calibration images $X_1,\dots,X_n$ are i.i.d.\ from the
nominal law $P_0$, and $(X_0,A)$ is independent of $(X_1,\dots,X_n)$. The null mass
$G_0^{H_0}=\sum_{u\in H_0} g_u(S_0(u))$ is stochastically dominated by $G(X')$, the mass of an
image $X'\sim P_0$. \emph{Buffered version} (radius $r$): the same with $H_0$ replaced by
$H_0^r$.
\end{assumption}

\paragraph{A primitive sufficient condition: local modification with a finite receptive field.}
Suppose $X_0$ is obtained from a nominal image $\tilde X\sim P_0$ by changing pixels inside $A$
only, and $S(u)$ depends only on pixels within distance $\rho$ of $u$. Then for $r\ge\rho$ the
scores of $X_0$ and $\tilde X$ coincide on $H_0^r$, so $G_0^{H_0^r}\le G(\tilde X)$ pointwise.

\begin{lemma}[Mass-share identity]\label{lem:share}
If $(G_0,\dots,G_n)$ are nonnegative and exchangeable and $T=\sum_{j=0}^n G_j$, then
$\mathbb E[G_0/T]=\mathbb P(T>0)/(n+1)\le 1/(n+1)$, with $0/0:=0$.
\end{lemma}
\begin{proof}
By exchangeability, $\mathbb E[G_j/T]$ does not depend on $j$. Since
$\sum_{j=0}^n G_j/T=\mathbf 1\{T>0\}$, summing over $j$ gives
$(n+1)\,\mathbb E[G_0/T]=\mathbb P(T>0)$.
\end{proof}

\paragraph{Theorem~\ref{thm:main} (formal statement).}
\begin{enumerate}
\item[(a)] Under Assumption~\ref{as:exch} with $X_0$ nominal,
$\mathbb E\big[\sum_{u\in U}e(u)\big]=m\,\mathbb P(G_0+C>0)\le m$.
\item[(b)] Under Assumption~\ref{as:dom}, $\mathbb E\big[\sum_{u\in H_0}e(u)\big]\le m$, so the
$e(u)$ are compound e-values for the random null set $H_0$. Under the buffered version,
$\mathbb E\big[\sum_{u\in H_0^r}e(u)\big]\le m$.
\item[(c)] Let $R$ be the e-BH rejection set at level $\alpha$: reject the $k^\star$ largest
e-values, $k^\star=\max\{k: e_{(k)}\ge m/(\alpha k)\}$. Under the conditions of (a) or (b),
$\mathrm{FDR}=\mathbb E\big[|R\cap H_0|/\max(|R|,1)\big]\le\alpha$. Under the buffered condition,
$\mathrm{FDR}_r=\mathbb E\big[|R\cap H_0^r|/\max(|R|,1)\big]\le\alpha$. No assumption is made on
the dependence between units.
\item[(d)] Take $B$ test images sharing the calibration set, each satisfying the conditions of
(a) or (b) on its own. e-BH applied to all $Bm$ units controls the FDR of the pooled family of
$Bm$ hypotheses at level $\alpha$, whatever the dependence between test images. Per-image
guarantees such as Corollary~\ref{cor:image}(i) do not carry over: a nominal image can be flagged
more often when it shares a batch with strongly defective images.
\item[(e)] Let $e^{(1)},\dots,e^{(K)}$ be built from functions $g^{(1)},\dots,g^{(K)}$ as in
\eqref{eq:evalue}, and let $w_k\ge0$ with $\sum_k w_k=1$. If each $g^{(k)}$ satisfies the
conditions of (a) or (b), with dominance holding for every $g^{(k)}$, then $\sum_k w_k e^{(k)}$
satisfies the inequalities in (a)--(b), and hence (c)--(d).
\end{enumerate}

\begin{proof}[Proof of Theorem~\ref{thm:main}]
(a) $\sum_u e(u)=(n+1)m\,G_0/(G_0+C)$; apply Lemma~\ref{lem:share}.

(b) Since $g_u\ge0$ we have $G_0\ge G_0^{H_0}$, hence
\[\sum_{u\in H_0}e(u)=\frac{(n+1)m\,G_0^{H_0}}{G_0+C}\le (n+1)m\,f_C\big(G_0^{H_0}\big),
\qquad f_C(x)=\frac{x}{x+C},\]
where $f_C$ is bounded and nondecreasing on $[0,\infty)$ for every $C\ge0$ (with
$f_0(x)=\mathbf 1\{x>0\}$). Because $(X_0,A)$ is independent of the calibration images,
conditionally on them the law of $G_0^{H_0}$ is its marginal law, which is dominated by that of
$G(X')$ with $X'\sim P_0$ independent of everything else. Hence
$\mathbb E[f_C(G_0^{H_0})\mid X_{1:n}]\le\mathbb E[f_C(G(X'))\mid X_{1:n}]$. Taking expectations
and applying Lemma~\ref{lem:share} to the i.i.d.\ sequence $(X',X_1,\dots,X_n)$ gives
$\mathbb E[\sum_{u\in H_0}e(u)]\le(n+1)m\,\mathbb E[G(X')/(G(X')+C)]\le m$. The buffered
statement is identical with $H_0^r$ in place of $H_0$.

(c) If $|R|=k^\star\ge1$, every rejected unit has $e(u)\ge m/(\alpha k^\star)$. So
$\mathbf 1\{u\in R\}/\max(|R|,1)\le\alpha e(u)/m$ for all $u$ (trivially if $u\notin R$).
Summing over $u\in H_0$ (or $H_0^r$) and taking expectations gives
$\mathrm{FDR}\le(\alpha/m)\,\mathbb E[\sum_{u\in H_0}e(u)]\le\alpha$ by (a) or (b). This is the
argument of \citet{wang2022ebh} for compound e-values \citep{ignatiadis2024compound}.

(d) With $Bm$ hypotheses the same argument gives
$\mathbf 1\{u\in R\}/\max(|R|,1)\le\alpha e(u)/(Bm)$. Summing over the null units of all images and
applying (a) or (b) to each image separately gives $\mathrm{FDR}\le(\alpha/(Bm))\cdot Bm$.

(e) The expectations in (a) and (b) are linear in $e$, and each term satisfies the bound.
\end{proof}
The bound in (c) is $\alpha$, not $\alpha|H_0|/m$: compound e-values only guarantee that the
null sum is at most $m$ in expectation.

\paragraph{A bound without dominance.}
The inequality $\mathbf 1\{u\in R\}/\max(|R|,1)\le\alpha e(u)/m$ in the proof of (c) holds
pointwise. Hence, for any law of the test image and without Assumption~\ref{as:dom},
\[\mathrm{FDR}_r\le\alpha\bar e_r,\qquad \bar e_r=\mathbb E\Big[\frac1m\sum_{u\in H_0^r}e(u)\Big].\]
For single-level EXCEED, $\frac1m\sum_{u\in H_0^r}e(u)=(n+1)V_r/(N_0+C)$, where $V_r$ counts the
exceedances in $H_0^r$. Assumption~\ref{as:dom} implies $\bar e_r\le1$. $\bar e_r$ can be
estimated from defective images with ground-truth masks; we report this estimate as the dominance
diagnostic.

\paragraph{Corollary~\ref{cor:image} (formal statement).}
\begin{enumerate}
\item[(i)] e-BH rejects some unit only if $E_{\mathrm{img}}=\sum_u e(u)/m\ge 1/\alpha$. Under
Assumption~\ref{as:exch} with $X_0$ nominal, $\mathbb E[E_{\mathrm{img}}]\le1$, so the probability
that a nominal image receives any flag is at most $\alpha$.
\item[(ii)] (Contamination.) Suppose the calibration images are i.i.d.\ from a law $Q$ whose
masses dominate the nominal ones, $G(X_i)\ge_{\mathrm{st}}G(X')$ with $X'\sim P_0$. For instance,
$Q$ mixes $P_0$ with defective images whose defects only add mass. Then (b)--(c) continue to hold
for test images that satisfy Assumption~\ref{as:dom} with respect to $P_0$, including nominal
ones.
\item[(iii)] (Single level.) For $g_u=\mathbf 1\{s\ge t\}$, e-BH rejects all units with
$S_0(u)\ge t$ if $N_0(t)>0$ and $\alpha(n+1)N_0(t)\ge N_0(t)+C(t)$, and nothing otherwise. In
particular, rejections require $\alpha(n+1)\ge1$.
\end{enumerate}

\begin{proof}[Proof of Corollary~\ref{cor:image}]
(i) If $k^\star\ge1$, the $k^\star$ largest e-values are each at least $m/(\alpha k^\star)$, so
$\sum_u e(u)\ge m/\alpha$. Markov's inequality and Theorem~\ref{thm:main}(a) give the bound.

(ii) $f_C$ in the proof of Theorem~\ref{thm:main}(b) is nonincreasing in $C$. Couple $C\ge C'$,
where $C'$ is the calibration mass under $P_0$; the rest of the argument is unchanged.

(iii) All exceedances share the value $(n+1)m/(N_0+C)$, and all other units have value $0$. The
e-BH condition with $k=N_0$ reads $(n+1)m/(N_0+C)\ge m/(\alpha N_0)$.
\end{proof}

\begin{proposition}[Threshold mixtures in closed form]\label{prop:mixture}
Let $t_{(1)}<\dots<t_{(K)}$, $t_{(K+1)}:=\infty$, and weights $w_{(j)}\ge0$. Let
$e=\sum_j w_{(j)}e^{(j)}$, with $e^{(j)}$ the single-level e-values at $t_{(j)}$. Units with
$S_0(u)\in[t_{(j)},t_{(j+1)})$ share the value
$L_j=\sum_{i\le j}w_{(i)}(n+1)m/(N_0(t_{(i)})+C(t_{(i)}))$. e-BH rejects
$\{u:S_0(u)\ge t_{(j^\star)}\}$, where $j^\star$ is the smallest $j$ with $N_0(t_{(j)})>0$ and
$L_j\ge m/(\alpha N_0(t_{(j)}))$. It rejects nothing if there is no such $j$.
\end{proposition}
\begin{proof}
Sorted in decreasing order, the e-values form blocks: $e_{(k)}=L_j$ for
$N_0(t_{(j+1)})<k\le N_0(t_{(j)})$. Within a block, the condition $e_{(k)}\ge m/(\alpha k)$ is
easiest at the block's largest $k$, namely $k=N_0(t_{(j)})$. The e-BH index $k^\star$ is the
largest satisfying $k$, which corresponds to the lowest satisfying level.
\end{proof}

\paragraph{Proposition~\ref{prop:barrier} (formal statement).}
Let $p(u)=(1+\#\{i\le n: S_i(u)\ge S_0(u)\})/(n+1)$. Each $p(u)$ is valid under
Assumption~\ref{as:exch}, and $p(u)\ge 1/(n+1)$. Hence BH at level $\alpha$ rejects either
nothing or at least $\lceil m/(\alpha(n+1))\rceil$ units. The same holds for e-BH applied to any
e-values bounded by $n+1$, for instance location-wise conformal e-values.

\begin{proof}[Proof of Proposition~\ref{prop:barrier}]
Validity is the usual rank argument at a fixed location. BH rejects $k\ge1$ units only if
$p_{(k)}\le\alpha k/m$; since $p_{(k)}\ge1/(n+1)$, this forces $k\ge m/(\alpha(n+1))$. For e-BH,
$n+1\ge e_{(k)}\ge m/(\alpha k)$ gives the same bound.
\end{proof}
A defect of area $|A|<m/(\alpha(n+1))$ can therefore only be flagged together with at least
$m/(\alpha(n+1))-|A|$ other units.

\paragraph{Proposition~\ref{prop:pooled} (formal statement).}
Let $p(u)=(1+C(S_0(u)))/(nm+1)$, where $C(s)=\sum_i N_i(s)$ counts calibration units with score
at least $s$.
\begin{enumerate}
\item[(a)] BH at level $\alpha$ rejects $\{u:S_0(u)\ge\hat s\}$, where $\hat s$ is the smallest
test score $s$ with $\alpha N_0(s)(nm+1)/m\ge 1+C(s)$; it rejects nothing if no test score
qualifies. By comparison, single-level EXCEED at a threshold $t$ fixed in advance rejects
$\{S_0\ge t\}$ iff $\alpha(n+1)N_0(t)\ge N_0(t)+C(t)$. Pooled BH is thus a count comparison of
the same form, with two differences: the level is chosen after seeing the test image, and the
test image's own exceedances are left out of the null count.
\item[(b)] Fix $\alpha\in(0,1)$, $\delta\in(0,1)$ and $m$ with $(1+m^{-\delta})<\alpha(1-\delta)\ln m$
(for example $\alpha=0.1$, $\delta=1/4$, $m\ge2^{20}$), and let $q\in(0,1)$. Consider the
following nominal law:
  \begin{itemize}
  \item an image draws a level $L\sim\mathrm{Unif}(0,\bar L)$, with
  $\bar L=(1-\delta)\ln m/\ln(1/q)$;
  \item it has $h=\lceil m q^{L}\rceil$ ``hot'' units at uniformly random locations, with score
  $1+L$;
  \item the other units have i.i.d.\ $\mathrm{Unif}(0,1)$ scores.
  \end{itemize}
Then, for a nominal test image independent of i.i.d.\ calibration images, the FDR of pooled BH
tends to $1$ as $n\to\infty$. At the same time, for a uniformly random unit $V$ of the test
image, $p(V)$ is asymptotically valid.
\end{enumerate}

\begin{proof}[Proof of Proposition~\ref{prop:pooled}]
(a) $p$ is nonincreasing in the score, so BH rejects a superlevel set of $S_0$. With test scores
sorted in decreasing order, $p_{(k)}=(1+C(s_{(k)}))/(nm+1)$. The BH condition
$p_{(k)}\le\alpha k/m$ with $k=N_0(s_{(k)})$ is the displayed inequality. The EXCEED condition is
Corollary~\ref{cor:image}(iii).

(b) Let the test image have level $L_0$ and $h_0$ hot units.
\begin{itemize}
\item All hot units of the test image share the p-value
$p_{\mathrm{hot}}=(1+\sum_{i:L_i\ge L_0}h_i)/(nm+1)$, since cold calibration scores lie in
$[0,1)$.
\item Cold test units have p-values at least $(1+\sum_ih_i)/(nm+1)\ge p_{\mathrm{hot}}$. So BH
rejects the $h_0$ hot units whenever $p_{\mathrm{hot}}\le\alpha h_0/m$, and every rejection is
false.
\item Because $mq^{L}>m^{\delta}$ on the support, $h\le mq^{L}(1+m^{-\delta})$.
\item By the strong law, and using that the test image is independent of the calibration images,
for each fixed $L_0$
\[\frac1n\sum_{i:L_i\ge L_0}h_i\to\mathbb E[h\,\mathbf 1\{L\ge L_0\}]
\le(1+m^{-\delta})\,\frac{m\,(q^{L_0}-q^{\bar L})}{\bar L\ln(1/q)}
<(1+m^{-\delta})\frac{m\,q^{L_0}}{(1-\delta)\ln m}\quad\text{a.s.}\]
\item Hence
$\lim_n p_{\mathrm{hot}}<(1+m^{-\delta})q^{L_0}/((1-\delta)\ln m)<\alpha q^{L_0}\le\alpha h_0/m$
by the assumption on $m$. So $\mathbf 1\{p_{\mathrm{hot}}\le\alpha h_0/m\}\to1$ almost surely for
every $L_0$.
\item By bounded convergence, the probability of a rejection, which equals the FDR, tends to one.
\item For validity, $p(V)\to\bar F(S_0(V))$ almost surely, where $\bar F(s)$ is the probability
that a uniformly random unit of a nominal image scores at least $s$. Since $S_0(V)$ has that same
law, $\bar F(S_0(V))$ is super-uniform.
\end{itemize}
\end{proof}

\paragraph{Remarks on Proposition~\ref{prop:pooled}.}
\begin{itemize}
\item The failure comes from dependence within an image rather than from invalid p-values: the
higher the level, the fewer the hot units. This violates the positive regression dependence
under which BH is valid \citep{benjamini2001}.
\item Because pooled p-values are valid on average over units, the BY bound gives
$\limsup_n\mathrm{FDR}\le\alpha\sum_{k\le m}1/k$ on nominal test images. So the FDR can only tend
to one when $\alpha\sum_{k\le m}1/k\ge1$. The condition on $m$ in (b) makes this explicit; it
requires $m$ of order $10^6$ at $\alpha=0.1$.
\item The simulation in Section~\ref{sec:experiments} uses $m=256^2$, outside the regime covered
by the proof. There the effect is shown numerically only.
\item We do not claim validity of pooled BY for defective test images.
\end{itemize}

\paragraph{Theorem~\ref{thm:boundary} (formal statement).}
Fix a threshold $t$, and consider the model $\mathcal M(\lambda,a)$:
\begin{itemize}
\item every nominal image has exactly $\lambda\ge1$ exceedances of $t$;
\item the test image has $\lambda$ null exceedances plus $a\ge0$ defect exceedances, and every
defect unit exceeds $t$; let $E$ be its exceedance set;
\item conditionally on all observed scores $S_0,\dots,S_n$, the defect set is uniformly
distributed over the $\binom{\lambda+a}{a}$ subsets of $E$ of size $a$, that is,
$\mathbb P(A=B\mid S_0,\dots,S_n)=\binom{\lambda+a}{a}^{-1}$ for every $a$-subset $B\subseteq E$.
\end{itemize}
The last condition says that the defect's exceedances are \emph{indistinguishable} from nominal
ones given the data. Consider procedures $R=R(S_0,\dots,S_n,\xi)$ whose internal randomness $\xi$
is independent of $(A,S_0,\dots,S_n)$.
\begin{enumerate}
\item[(a)] Every such procedure with $\mathrm{FDR}\le\alpha$ satisfies
$\mathbb P(R\ne\emptyset)\le\alpha(\lambda+a)/\lambda$. Flagging with probability one therefore
requires $a\ge\lambda(1-\alpha)/\alpha$.
\item[(b)] Assume $\alpha(n+1)>1$. Single-level EXCEED at $t$ flags exactly $E$ if
$a\ge a_n:=\lambda(1-\alpha)(n+1)/(\alpha(n+1)-1)$, and nothing otherwise. Moreover $a_n$
decreases to $\lambda(1-\alpha)/\alpha$ as $n\to\infty$.
\end{enumerate}

\begin{proof}[Proof of Theorem~\ref{thm:boundary}]
(a) Condition on $(S_0,\dots,S_n,\xi)$, so that $R$ is fixed. Each unit of $R\cap E$ is null with
conditional probability $\lambda/(\lambda+a)$. Each unit of $R\setminus E$ is null, because
$A\subseteq E$. Hence, on $\{R\ne\emptyset\}$,
$\mathbb E[\mathrm{FDP}\mid S,\xi]=\big(|R\setminus E|+|R\cap E|\lambda/(\lambda+a)\big)/|R|
\ge\lambda/(\lambda+a)$. Taking expectations,
$\alpha\ge\mathrm{FDR}\ge\mathbb P(R\ne\emptyset)\lambda/(\lambda+a)$.

(b) Here $N_0(t)=\lambda+a$ and $C(t)=n\lambda$. Corollary~\ref{cor:image}(iii) gives the
rejection condition $(\lambda+a)(\alpha(n+1)-1)\ge n\lambda$, which for $\alpha(n+1)>1$ is
equivalent to $a\ge a_n$. Finally, $a_n=\lambda(1-\alpha)/(\alpha-1/(n+1))$ decreases in $n$.
\end{proof}

\paragraph{Remarks on Theorem~\ref{thm:boundary}.}
\begin{itemize}
\item In $\mathcal M(\lambda,a)$, $a_n$ converges to the minimal count $\lambda(1-\alpha)/\alpha$
for flagging with probability one.
\item Below $a_n$, EXCEED flags with probability zero. A randomised rule that flags $E$ with
probability $\alpha(\lambda+a)/\lambda$ attains (a) with equality, but it is of no practical use.
\item If the defect's exceedances can be told apart from nominal ones, the boundary does not
apply. For instance, when defect scores exceed the support of nominal scores, a higher threshold
localises them with FDR zero.
\end{itemize}

\begin{proposition}[Region-level FDR]\label{prop:region}
Fix $t$, a connectivity and $r\ge0$. Let $K_j$ be the number of connected components of
$\{u:S_j(u)\ge t\}$ in image $j$. For the test image, call a component null if it does not
intersect $D_r(A)$, and let $V$ be the number of null components. Assume that $V$ is
stochastically dominated by the component count of an independent nominal image, with the rest
of Assumption~\ref{as:dom} in force. Consider the rule that flags all components of the test
image if $K_0>0$ and $\alpha(n+1)K_0\ge K_0+\sum_iK_i$, and flags nothing otherwise. Its
region-level FDR, $\mathbb E[V\mathbf 1\{\text{flag}\}/\max(K_0,1)]$, is at most $\alpha$.
\end{proposition}
\begin{proof}
On the flagging event, $V/K_0\le\alpha(n+1)V/(K_0+\sum_iK_i)\le\alpha(n+1)V/(V+\sum_iK_i)$,
because $V\le K_0$. The expectation of the right-hand side is at most $\alpha$, by the argument of
Theorem~\ref{thm:main}(b) with masses replaced by component counts.
\end{proof}
The local-modification condition above implies this component dominance when $r\ge\rho+1$, with
distances measured in the metric that matches the connectivity. Let $\tilde X$ be the nominal
image that $X_0$ modifies inside $A$, and let $Q$ be a null component of $\{S_0\ge t\}$. Every unit
of $Q$ lies at distance greater than $r$ from $A$, so every neighbour of $Q$ lies at distance
greater than $r-1\ge\rho$. The scores of $X_0$ and $\tilde X$ therefore agree on $Q$ and on its
neighbours, and $Q$ is also a component of $\{\tilde S\ge t\}$. Distinct null components map to
distinct components, so $V\le K(\tilde X)$ pointwise. With $r=\rho$ this can fail: a neighbour at
distance exactly $\rho$ may change score and merge or split components.

\paragraph{Choices that break validity.}
Thresholds, weights and the scorer must be functions of $D_{\mathrm{fit}}$. They may also be
symmetric functions of the $n+1$ images, but that only yields the nominal statement (a). Three
choices fail:
\begin{itemize}
\item \emph{Per-location thresholds at the calibration maxima with strict exceedance}, that is
$g_u(s)=\mathbf 1\{s>\max_iS_i(u)\}$. This makes $C=0$, so once $\alpha(n+1)\ge1$ any exceedance
of the test image is flagged. For $m$ independent units with continuous scores, a nominal image is
then flagged with probability $1-(n/(n+1))^m$.
\item \emph{A threshold taken from the test image and applied to the calibration counts}, e.g.\
$t=\max_uS_0(u)$. Under the law of Proposition~\ref{prop:pooled}(b) the resulting rule flags
nominal images with probability tending to one.
\item \emph{A memory bank that contains the calibration images.} This deflates their scores and
hence $C$.
\end{itemize}
Selecting the best of several functions $g$ after seeing the data is not covered by
Theorem~\ref{thm:main} and can inflate the FDR. Averaging their e-vectors
(Theorem~\ref{thm:main}(e)) is valid.

\paragraph{Image test followed by thresholding.}
A conformal image-level test followed by flagging $\{S_0\ge t\}$ is not FDR-valid. Suppose every
nominal image has $\lambda$ exceedances of $t$, and a defective image has $\lambda$ null and $a$
defect exceedances. If the image-level test rejects this image with probability close to one (for
instance, because the defect's scores are extreme), the FDR is close to $\lambda/(\lambda+a)$,
which exceeds $\alpha$ for $a<\lambda(1-\alpha)/\alpha$.

\section{Experimental details and additional results}\label{app:experiments}

\paragraph{Data and licences.}
\begin{itemize}
\item \textbf{MVTec AD} \citep{bergmann2019mvtec}: 15 categories, CC BY-NC-SA 4.0. Obtained
from a public mirror of the original directory layout, with ground-truth masks.
\item \textbf{VisA} \citep{zou2022visa}: 12 categories, CC BY 4.0. Obtained from the official
archive and used with the official one-class split file. For each category we pooled the nominal
images of the official train and test splits.
\item \textbf{BTAD} \citep{mishra2021vtadl}: 3 products, CC BY-SA. Obtained from the official
archive; used only in the post-registration experiments below. Nominal train and test images are
pooled, and defective test images come with ground-truth masks.
\item All images and masks were resized to $256\times256$ (bilinear for images, nearest for
masks).
\end{itemize}

\paragraph{Detectors.}
Every detector is fitted only on the fit split, so calibration, tuning and test images never
enter a memory bank or a Gaussian fit.
\begin{itemize}
\item \textbf{PatchCore-style.} Layers 2 and 3 of a WideResNet-50 with torchvision ImageNet
weights, hosted on the Hugging Face hub by \texttt{timm}. Features are aggregated with a
$3\times3$ average, concatenated on a $32\times32$ grid, and scored by the exact
nearest-neighbour distance to a memory bank of all fit-split patches (at most $3\times10^5$,
randomly subsampled). Maps are bilinearly upsampled and Gaussian-smoothed ($\sigma=4$ pixels).
\item \textbf{DINOv2.} ViT-B/14 patch tokens at $448$ pixels ($32\times32$ grid), scored by one
minus the maximum cosine similarity to the bank.
\item \textbf{PaDiM-style.} Layers 1--3 of a ResNet-18 (100 random channels) on a $64\times64$
grid, scored by the Mahalanobis distance to a per-location Gaussian with ridge $0.01$.
\end{itemize}

\paragraph{Splits and thresholds.}
\begin{itemize}
\item Per category, the nominal pool is split once into fit ($40\%$, at most $200$ images) and
tuning ($10\%$, at least $8$) sets.
\item The remaining $n_{\mathrm{pool}}$ nominal images are re-split $\NumResplits$ times into
$h=\max(10,\lfloor n_{\mathrm{pool}}/4\rfloor)$ held-out nominal test images and
$n=n_{\mathrm{pool}}-h$ calibration images. This gives between $\NCalMin$ and $\NCalMax$
calibration images per category.
\item EXCEED's threshold is the largest score over the tuning images. The ``design'' threshold
is the smallest tuning threshold whose mean number of connected components per tuning image is
at most $\alpha/2$.
\end{itemize}

\paragraph{Metrics.}
\begin{itemize}
\item For each anomalous test image and rule we record:
  \begin{itemize}
  \item the strict FDP;
  \item the buffered FDP for $r\in\{8,16,24,32\}$ pixels;
  \item the region FDP, the fraction of flagged 4-connected components that do not meet the
  defect ($r=0$, the headline metric) or its 8-pixel dilation ($r=8$,
  Table~\ref{tab:buffer});
  \item the pixel TPR;
  \item whether each ground-truth component is hit.
  \end{itemize}
\item Per-image values are averaged over re-splits, and then over images. Standard errors are
over images.
\item Nominal false alarms are averaged over held-out nominal images and re-splits.
\item Region FDPs for rules whose threshold changes with the calibration draw (MaxThr, pooled
BH and BY, percentile, CRC, oracle, and the hybrid when it uses the MaxThr threshold) are
computed on the first five re-splits; their pixel-level metrics use all re-splits.
\item Per-location BH is evaluated on two re-splits, because of its cost.
\item Fewer re-splits widen a rule's standard errors. This makes a true violation harder to
detect for these rules, not easier.
\item Dilations and buffers use the city-block distance ($r$ iterations of a 4-connected
dilation), which matches the 4-connectivity of components (Proposition~\ref{prop:region}).
\end{itemize}

\paragraph{Dominance diagnostic.}
For single-level EXCEED at the tuning maximum, $\sum_{u\in H_0^r}e(u)/m=(n+1)V_r/(N_0+C)$, where
$V_r$ counts exceedances in $H_0^r$. Its mean over anomalous images and re-splits estimates
$\bar e_r$, which Assumption~\ref{as:dom} bounds by $1$ and which bounds the FDR in general,
$\FDR_r\le\alpha\bar e_r$ (Appendix~\ref{app:proofs}). We report it for $r=0$ and $r=24$, together
with the nominal-image value, which is at most $1$ by Lemma~\ref{lem:share}.

\paragraph{Compute.}
One workstation with RTX 5000 Ada GPUs (32\,GB). The recorded peak GPU memory of any scoring
run was $\ScorePeakGB$\,GB, and scoring one category took $\ScoreSecMin$--$\ScoreSecMax$\,s per
detector. Evaluation runs on CPU.

\paragraph{Synthetic fields.}
\begin{itemize}
\item $64\times64$ Gaussian fields smoothed with a Gaussian kernel ($\sigma=2$).
\item A fixed region has mean shifted by $2.5$, another has doubled standard deviation, and there
is an optional image-level shift with standard deviation $0.5$.
\item Scores are standardised per location using $200$ tuning images; $n=100$.
\item Defects are discs of radius $2$--$6$ with a mean shift equal to the amplitude.
\end{itemize}

\begin{figure}[h]
\centering
\includegraphics[width=\textwidth]{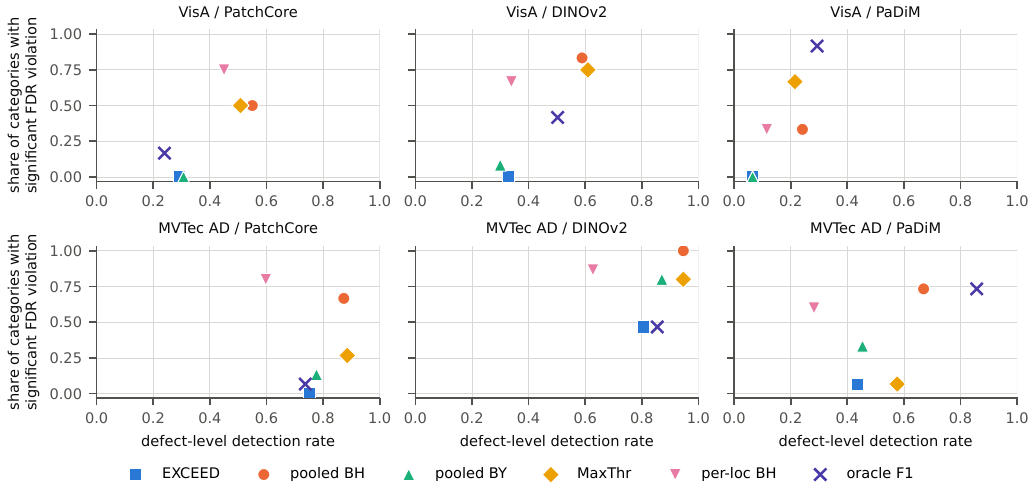}
\caption{Validity against detection power at $\alpha=0.1$. Each marker is one rule, averaged over
the categories of a dataset for one detector. The $x$-axis is the defect-level detection rate;
the $y$-axis is the share of categories with a significant region-level FDR violation.}
\label{fig:real}
\end{figure}

\paragraph{Validity against detection by dataset and detector.}
Figure~\ref{fig:real} shows the data of Table~\ref{tab:main} as validity against detection.

\paragraph{All rules.}
Table~\ref{tab:allrules} lists every rule we evaluated, for fit seed 0 at $\alpha=0.1$. The
percentile, CRC and oracle thresholds have no level; they are shown for reference.
\begin{itemize}
\item \emph{MaxThr} is the $\lceil(1-\alpha)(n+1)\rceil$-th smallest calibration maximum.
\item \emph{Percentile} thresholds are quantiles of all calibration pixel scores.
\item \emph{CRC} controls the expected fraction of flagged pixels in a nominal image. It takes
the smallest grid threshold $t$ with $(1+\sum_iN_i(t)/m)/(n+1)\le10^{-3}$.
\item The \emph{two-stage} rule runs the conformal image-level test on the maximum score at
level $\alpha$. If it rejects, it flags the pixels above the 90th percentile of the tuning
maxima.
\end{itemize}
Three observations from Table~\ref{tab:allrules}:
\begin{itemize}
\item CRC at $10^{-3}$ flags nothing. With a loss bounded by one it needs $(n+1)10^{-3}\ge1$,
that is, at least $999$ calibration images, more than any category has. This is another
resolution floor.
\item Percentile rules carry no guarantee. The 99.9th percentile violates both region-level FDR
and the nominal false-alarm level in many cells, while the 99.99th percentile rarely violates
either with the local detectors on these benchmarks. Nothing in the nominal data says which percentile controls the FDR on defective
images.
\item EXCEED variants with lower thresholds (tuning q90, the mixture) violate more often than the
tuning maximum. This is consistent with dominance being harder to meet at low thresholds, where
a defect's influence adds many exceedances outside the buffer.
\end{itemize}

\begin{table}[h]
\centering
\footnotesize
\setlength{\tabcolsep}{4pt}
% generated by paper/build_evidence.py -- do not edit
\begin{tabular}{l cccc ccc}
\toprule
& \multicolumn{4}{c}{PatchCore, PaDiM} & \multicolumn{3}{c}{DINOv2} \\
rule & reg. & buf. & FA & det. & reg. & buf. & det. \\
\midrule
EXCEED, tuning max (primary) & 1/54 & 2/54 & 0/54 & 0.41 & 7/27 & 3/27 & 0.59 \\
EXCEED, tuning q90 & 6/54 & 8/54 & 0/54 & 0.49 & 17/27 & 7/27 & 0.72 \\
EXCEED, 4-threshold mixture & 6/54 & 7/54 & 0/54 & 0.44 & 13/27 & 7/27 & 0.63 \\
EXCEED, design rule & 2/54 & 3/54 & 0/54 & 0.46 & 9/27 & 4/27 & 0.66 \\
EXCEED-R, tuning max (primary) & 0/54 & 1/54 & 0/54 & 0.36 & 6/27 & 2/27 & 0.55 \\
EXCEED-R, tuning q90 & 5/54 & 2/54 & 0/54 & 0.24 & 14/27 & 6/27 & 0.48 \\
EXCEED-R, above tuning max & 0/54 & 2/54 & 0/54 & 0.35 & 6/27 & 2/27 & 0.50 \\
EXCEED-R, design rule & 3/54 & 3/54 & 0/54 & 0.39 & 8/27 & 3/27 & 0.62 \\
Hybrid (EXCEED $\cup$ MaxThr at $\alpha/2$) & 3/54 & 4/54 & 0/54 & 0.50 & 11/27 & 5/27 & 0.74 \\
Image test, then threshold & 17/54 & 16/54 & 0/54 & 0.58 & 19/27 & 9/27 & 0.79 \\
MaxThr & 19/54 & 15/54 & 0/54 & 0.57 & 21/27 & 7/27 & 0.80 \\
Pooled BH & 31/54 & 29/54 & 0/54 & 0.60 & 25/27 & 21/27 & 0.79 \\
Pooled BY & 7/54 & 6/54 & 0/54 & 0.42 & 13/27 & 5/27 & 0.62 \\
Per-location BH & 34/54 & 21/54 & 0/54 & 0.37 & 21/27 & 16/27 & 0.50 \\
99.9th nominal percentile & 30/54 & 22/54 & 26/54 & 0.62 & 27/27 & 13/27 & 0.84 \\
99.99th nominal percentile & 0/54 & 1/54 & 0/54 & 0.48 & 9/27 & 4/27 & 0.70 \\
CRC, pixel FPR $\le10^{-3}$ & 0/54 & 0/54 & 0/54 & 0.00 & 0/27 & 0/27 & 0.00 \\
Oracle F1$^\dagger$ & 25/54 & 19/54 & 24/54 & 0.56 & 12/27 & 4/27 & 0.70 \\
\bottomrule
\end{tabular}

\caption{All rules at $\alpha=0.1$, fit seed 0. Entries are significant violations / categories
for region-level FDR (reg.), buffered pixel FDR at $r=24$ (buf.) and nominal false alarms (FA),
followed by the mean defect-level detection rate (det.). $^\dagger$Uses test labels.}
\label{tab:allrules}
\end{table}

\paragraph{Other levels.}
Table~\ref{tab:alpha} repeats the region-level comparison at $\alpha\in\{0.05,0.1,0.2\}$.

\begin{table}[h]
\centering
\footnotesize
\setlength{\tabcolsep}{4pt}
% generated by paper/build_evidence.py -- do not edit
\begin{tabular}{l cccccc}
\toprule
& \multicolumn{2}{c}{$\alpha=0.05$} & \multicolumn{2}{c}{$\alpha=0.1$} & \multicolumn{2}{c}{$\alpha=0.2$} \\
rule & reg. (local / ViT) & det. & reg. (local / ViT) & det. & reg. (local / ViT) & det. \\
\midrule
EXCEED, tuning max & 0/54 / 9/27 & 0.38 & 1/54 / 7/27 & 0.41 & 0/54 / 5/27 & 0.42 \\
EXCEED-R, tuning max & 1/54 / 9/27 & 0.30 & 0/54 / 6/27 & 0.36 & 0/54 / 5/27 & 0.42 \\
Hybrid (EXCEED $\cup$ MaxThr at $\alpha/2$) & 3/54 / 11/27 & 0.42 & 3/54 / 11/27 & 0.50 & 3/54 / 11/27 & 0.57 \\
MaxThr & 15/54 / 19/27 & 0.50 & 19/54 / 21/27 & 0.57 & 17/54 / 18/27 & 0.65 \\
Pooled BH & 29/54 / 22/27 & 0.54 & 31/54 / 25/27 & 0.60 & 28/54 / 24/27 & 0.68 \\
Pooled BY & 7/54 / 14/27 & 0.40 & 7/54 / 13/27 & 0.42 & 5/54 / 13/27 & 0.46 \\
\bottomrule
\end{tabular}

\caption{Significant region-level FDR violations (local detectors / DINOv2) and mean detection
(local detectors) at three levels, fit seed 0.}
\label{tab:alpha}
\end{table}

\paragraph{Buffer radius.}
The radius $r=24$ (three feature strides) was fixed before the final run. Table~\ref{tab:buffer}
shows how the number of significant violations changes with $r$. Violations of buffered pixel FDR
fall as $r$ grows, for every rule in the table. At $r=8$ all of them violate in many cells, because the score
halo around a defect extends beyond $8$ pixels. Region-level counts decrease only slightly from
$r=0$ to $r=8$.

\begin{table}[h]
\centering
\footnotesize
\setlength{\tabcolsep}{4pt}
% generated by paper/build_evidence.py -- do not edit
\begin{tabular}{l cccccc}
\toprule
& \multicolumn{4}{c}{buffered pixel FDR} & \multicolumn{2}{c}{region FDR} \\
rule & $r{=}8$ & $r{=}16$ & $r{=}24$ & $r{=}32$ & $r{=}0$ & $r{=}8$ \\
\midrule
EXCEED, tuning max & 16 / 10 & 7 / 4 & 2 / 3 & 1 / 2 & 1 / 7 & 1 / 7 \\
EXCEED-R, tuning max & 14 / 9 & 6 / 3 & 1 / 2 & 1 / 2 & 0 / 6 & 0 / 6 \\
Hybrid (EXCEED $\cup$ MaxThr at $\alpha/2$) & 24 / 14 & 13 / 6 & 4 / 5 & 1 / 5 & 3 / 11 & 1 / 10 \\
MaxThr & 38 / 19 & 26 / 9 & 15 / 7 & 10 / 6 & 19 / 21 & 15 / 19 \\
Pooled BH & 40 / 24 & 32 / 22 & 29 / 21 & 24 / 20 & 31 / 25 & 31 / 25 \\
Pooled BY & 23 / 14 & 10 / 7 & 6 / 5 & 3 / 5 & 7 / 13 & 6 / 13 \\
\bottomrule
\end{tabular}

\caption{Significant violations at $\alpha=0.1$ (local detectors, $\NumCellsLocal$ cells / DINOv2,
$\NumCellsVit$ cells), fit
seed 0, for buffered pixel FDR with radius $r$ and for region-level FDR with components counted
as true when they meet the defect dilated by $r$.}
\label{tab:buffer}
\end{table}

\paragraph{Replication across fit seeds.}
Fit seeds 1 and 2 draw new fit, tuning and calibration pools, and hence new detectors and
thresholds. The code and the protocol are unchanged. Table~\ref{tab:seeds} summarises the three
seeds, and Table~\ref{tab:seed1} repeats Table~\ref{tab:main} for seed 1. Over the three seeds,
EXCEED's region-level FDR significantly exceeded $\alpha$ in $\ExRegViolLocalAllSeeds$ of
$\NumCellsLocalAllSeeds$ local-detector cells. The counts were $\MaxRegViolLocalAllSeeds$ for
MaxThr, $\BhRegViolLocalAllSeeds$ for pooled BH and $\ByRegViolLocalAllSeeds$ for pooled BY.

\begin{table*}[h]
\centering
\footnotesize
\setlength{\tabcolsep}{3pt}
% generated by paper/build_evidence.py -- do not edit
\begin{tabular}{l ccccccccc}
\toprule
& \multicolumn{3}{c}{fit seed 0} & \multicolumn{3}{c}{fit seed 1} & \multicolumn{3}{c}{fit seed 2} \\
rule & reg.\ local & reg.\ ViT & det. & reg.\ local & reg.\ ViT & det. & reg.\ local & reg.\ ViT & det. \\
\midrule
EXCEED & 1/54 & 7/27 & 0.41 & 0/54 & 6/27 & 0.41 & 1/54 & 7/27 & 0.41 \\
EXCEED-R & 0/54 & 6/27 & 0.36 & 0/54 & 5/27 & 0.39 & 1/54 & 7/27 & 0.35 \\
Hybrid & 3/54 & 11/27 & 0.50 & 2/54 & 13/27 & 0.51 & 3/54 & 10/27 & 0.50 \\
MaxThr & 19/54 & 21/27 & 0.57 & 18/54 & 21/27 & 0.58 & 15/54 & 18/27 & 0.57 \\
pooled BH & 31/54 & 25/27 & 0.60 & 35/54 & 24/27 & 0.62 & 34/54 & 25/27 & 0.61 \\
pooled BY & 7/54 & 13/27 & 0.42 & 4/54 & 12/27 & 0.43 & 4/54 & 11/27 & 0.42 \\
\bottomrule
\end{tabular}

\caption{Significant region-level FDR violations at $\alpha=0.1$ for three fit seeds (local
detectors and DINOv2), with the mean defect-level detection of the local detectors.}
\label{tab:seeds}
\end{table*}

\begin{table*}[h]
\centering
\footnotesize
\setlength{\tabcolsep}{2pt}
% generated by paper/build_evidence.py -- do not edit
\begin{tabular}{llcccccccc}
\toprule
& & EXCEED & EXCEED-R & Hybrid & MaxThr & pooled BH & pooled BY & loc.\ BH & oracle$^\dagger$ \\
\midrule
VisA & PatchCore & 0/12\,(.29) & 0/12\,(.31) & 1/12\,(.44) & 5/12\,(.51) & 6/12\,(.53) & 0/12\,(.30) & 8/12\,(.48) & 1/12\,(.23) \\
 & DINOv2 & 0/12\,(.28) & 0/12\,(.29) & 3/12\,(.54) & 8/12\,(.62) & 9/12\,(.60) & 1/12\,(.33) & 8/12\,(.34) & 5/12\,(.50) \\
 & PaDiM & 0/12\,(.04) & 0/12\,(.05) & 0/12\,(.15) & 8/12\,(.23) & 5/12\,(.26) & 0/12\,(.07) & 5/12\,(.14) & 9/12\,(.27) \\
\midrule
MVTec AD & PatchCore & 0/15\,(.77) & 0/15\,(.74) & 1/15\,(.85) & 3/15\,(.89) & 11/15\,(.90) & 1/15\,(.80) & 12/15\,(.63) & 1/15\,(.73) \\
 & DINOv2 & 6/15\,(.82) & 5/15\,(.76) & 10/15\,(.92) & 13/15\,(.94) & 15/15\,(.95) & 11/15\,(.83) & 14/15\,(.66) & 5/15\,(.86) \\
 & PaDiM & 0/15\,(.43) & 0/15\,(.36) & 0/15\,(.52) & 2/15\,(.61) & 13/15\,(.69) & 3/15\,(.46) & 8/15\,(.30) & 11/15\,(.86) \\
\bottomrule
\end{tabular}

\caption{As Table~\ref{tab:main}, for fit seed 1.}
\label{tab:seed1}
\end{table*}

\paragraph{Post-registration experiments.}
The experiments below were designed after the final run, to probe robustness. They reuse the
thresholds, decision rules and metrics of the main protocol. Our implementation reproduces the
main protocol's summaries exactly when nothing is contaminated (a unit test in the supplement).
They use fit seed 0 and $20$ calibration re-splits.

\emph{Calibration size.} Table~\ref{tab:nsweep} fixes the number of calibration images at
$n\in\{20,50,100\}$, on every category whose nominal pool allows it. EXCEED had
$\ExRegViolLocalNTwenty$, $\ExRegViolLocalNFifty$ and $\ExRegViolLocalNHundred$ violations for
$n=20$, $50$ and $100$, and its detection barely changed ($\ExDetLocalNTwenty$ to
$\ExDetLocalNHundred$). Pooled BY, whose validity is only asymptotic, had
$\ByRegViolLocalNTwenty$ violations at $n=20$, against $\ByRegViolLocalNHundred$ at $n=100$.

\begin{table}[h]
\centering
\footnotesize
\setlength{\tabcolsep}{3pt}
% generated by paper/build_evidence.py -- do not edit
\begin{tabular}{l cccccccc}
\toprule
& \multicolumn{2}{c}{$n=20$} & \multicolumn{2}{c}{$n=50$} & \multicolumn{2}{c}{$n=100$} & \multicolumn{2}{c}{main} \\
rule & reg. & det. & reg. & det. & reg. & det. & reg. & det. \\
\midrule
EXCEED & 1/54 & 0.41 & 0/52 & 0.40 & 0/52 & 0.40 & 1/54 & 0.41 \\
EXCEED-R & 0/54 & 0.35 & 0/52 & 0.37 & 0/52 & 0.38 & 0/54 & 0.36 \\
Hybrid & 2/54 & 0.48 & 1/52 & 0.47 & 2/52 & 0.50 & 3/54 & 0.50 \\
MaxThr & 15/54 & 0.55 & 20/52 & 0.56 & 18/52 & 0.56 & 19/54 & 0.57 \\
pooled BH & 35/54 & 0.64 & 31/52 & 0.61 & 32/52 & 0.60 & 31/54 & 0.60 \\
pooled BY & 12/54 & 0.50 & 6/52 & 0.45 & 6/52 & 0.43 & 7/54 & 0.42 \\
\bottomrule
\end{tabular}

\caption{Significant region-level FDR violations (local detectors) and mean detection at
$\alpha=0.1$ with $n$ calibration images; ``main'' is the protocol of Table~\ref{tab:main}.}
\label{tab:nsweep}
\end{table}

\begin{figure}[h]
\centering
\includegraphics[width=\textwidth]{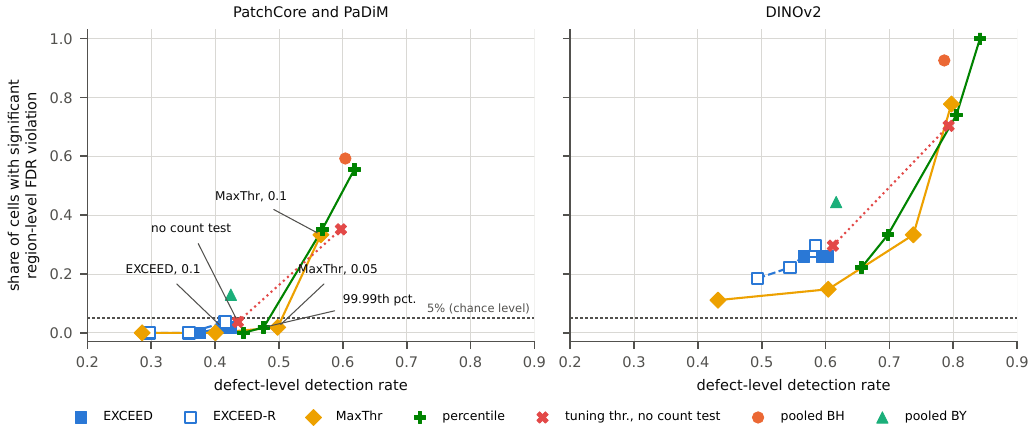}
\caption{Validity--power frontier at target level $0.1$ (fit seed 0). Each family is traced over
its own parameter: the level for EXCEED and MaxThr, the percentile for percentile rules, and the
tuning threshold for the rule without a count test. The dashed line marks $5\%$, the share of
cells a rule with FDR exactly $0.1$ would flag by chance.}
\label{fig:frontier}
\end{figure}

\emph{Validity--power frontier.} Figure~\ref{fig:frontier} and Table~\ref{tab:frontier} trace each
rule family over its own parameter, judged against the target level $0.1$.
\begin{itemize}
\item Run at stricter levels, MaxThr was as valid as EXCEED. At level $0.05$ it had
a violation count of $\MaxFivePctRegViolLocalFront$ of $\NumCellsLocalFront$ local-detector cells, with
detection $\MaxFivePctDetLocalFront$. EXCEED at level $0.1$ had $\ExFrontRegViolLocalFront$ and
$\ExFrontDetLocalFront$. The 99.99th nominal percentile behaved similarly
(violation count $\PctFourNinesRegViolLocalFront$, detection $\PctFourNinesDetLocalFront$).
\item EXCEED therefore does not detect more at matched validity. What distinguishes it is that
it was valid at the requested level. MaxThr also has a guarantee at that level (its FDR is at most
its family-wise error under dominance of the null maximum), but that guarantee failed in practice,
and the margin that made it valid is not given by its theory.
\item EXCEED's robustness owes much to its high threshold. The tuning maximum applied without the
count test had $\FixRegViolLocalFront$ region-level violations and detection $\FixDetLocalFront$,
but it exceeded the nominal false-alarm level in $\FixFaViolLocalFront$ cells. The count test is
what guarantees Corollary~\ref{cor:image}(i).
\end{itemize}

\begin{table}[h]
\centering
\footnotesize
\setlength{\tabcolsep}{4pt}
% generated by paper/build_evidence.py -- do not edit
\begin{tabular}{l cccc cc}
\toprule
& \multicolumn{4}{c}{PatchCore, PaDiM} & \multicolumn{2}{c}{DINOv2} \\
rule & reg. & buf. & FA & det. & reg. & det. \\
\midrule
EXCEED, level 0.05 & 0/54 & 2/54 & 0/54 & 0.38 & 7/27 & 0.57 \\
EXCEED, level 0.1 & 1/54 & 2/54 & 0/54 & 0.41 & 7/27 & 0.59 \\
EXCEED, level 0.2 & 1/54 & 2/54 & 0/54 & 0.42 & 7/27 & 0.60 \\
EXCEED-R, level 0.05 & 0/54 & 1/54 & 0/54 & 0.30 & 5/27 & 0.49 \\
EXCEED-R, level 0.1 & 0/54 & 1/54 & 0/54 & 0.36 & 6/27 & 0.54 \\
EXCEED-R, level 0.2 & 2/54 & 2/54 & 0/54 & 0.42 & 8/27 & 0.58 \\
MaxThr, level 0.01 & 0/54 & 1/54 & 0/54 & 0.29 & 3/27 & 0.43 \\
MaxThr, level 0.02 & 0/54 & 1/54 & 0/54 & 0.40 & 4/27 & 0.60 \\
MaxThr, level 0.05 & 1/54 & 4/54 & 0/54 & 0.50 & 9/27 & 0.74 \\
MaxThr, level 0.1 & 18/54 & 15/54 & 0/54 & 0.57 & 21/27 & 0.80 \\
99.9th percentile & 30/54 & 22/54 & 27/54 & 0.62 & 27/27 & 0.84 \\
99.95th percentile & 19/54 & 12/54 & 15/54 & 0.57 & 20/27 & 0.80 \\
99.99th percentile & 1/54 & 1/54 & 0/54 & 0.48 & 9/27 & 0.70 \\
99.995th percentile & 0/54 & 1/54 & 0/54 & 0.44 & 6/27 & 0.66 \\
tuning max, no count test & 2/54 & 2/54 & 2/54 & 0.44 & 8/27 & 0.61 \\
tuning q90, no count test & 19/54 & 19/54 & 20/54 & 0.60 & 19/27 & 0.79 \\
pooled BY, level 0.1 & 7/54 & 6/54 & 0/54 & 0.42 & 12/27 & 0.62 \\
pooled BH, level 0.1 & 32/54 & 29/54 & 0/54 & 0.60 & 25/27 & 0.79 \\
\bottomrule
\end{tabular}

\caption{Validity--power frontier at target level $0.1$ (fit seed 0): significant violations of
region-level FDR, buffered pixel FDR and the nominal false-alarm level, and mean defect-level
detection.}
\label{tab:frontier}
\end{table}

\emph{Calibration contamination.} Table~\ref{tab:contam} replaces a fraction $\pi$ of the
calibration images by randomly drawn defective images, which are then not test images. As
Corollary~\ref{cor:image}(ii) predicts, EXCEED stayed valid and became conservative. At
$\pi=20\%$ it had $\ExRegViolLocalContamTwenty$ violations in $\NumCellsLocalContamTwenty$
local-detector cells, but its detection fell to $\ExDetLocalContamTwenty$, because defective
calibration images inflate the calibration exceedance counts. MaxThr and pooled BH also became
more conservative ($\MaxRegViolLocalContamTwenty$ and $\BhRegViolLocalContamTwenty$ violations,
detection $\MaxDetLocalContamTwenty$ and $\BhDetLocalContamTwenty$). Contamination therefore
preserves validity at a substantial cost in power.

\begin{table}[h]
\centering
\footnotesize
\setlength{\tabcolsep}{3pt}
% generated by paper/build_evidence.py -- do not edit
\begin{tabular}{l cccccccc}
\toprule
& \multicolumn{2}{c}{$\pi=0\%$} & \multicolumn{2}{c}{$\pi=5\%$} & \multicolumn{2}{c}{$\pi=10\%$} & \multicolumn{2}{c}{$\pi=20\%$} \\
rule & reg. & det. & reg. & det. & reg. & det. & reg. & det. \\
\midrule
EXCEED & 1/54 & 0.41 & 0/54 & 0.29 & 0/54 & 0.19 & 0/54 & 0.08 \\
EXCEED-R & 0/54 & 0.36 & 0/54 & 0.31 & 0/54 & 0.15 & 0/54 & 0.06 \\
Hybrid & 3/54 & 0.50 & 0/54 & 0.37 & 0/54 & 0.22 & 0/54 & 0.12 \\
MaxThr & 19/54 & 0.57 & 9/54 & 0.53 & 3/54 & 0.44 & 1/54 & 0.25 \\
pooled BH & 31/54 & 0.60 & 18/54 & 0.45 & 6/54 & 0.31 & 0/54 & 0.18 \\
pooled BY & 7/54 & 0.42 & 0/54 & 0.10 & 0/54 & 0.05 & 0/54 & 0.03 \\
\bottomrule
\end{tabular}

\caption{Calibration contamination: significant region-level FDR violations (local detectors)
and mean detection at $\alpha=0.1$ when a fraction $\pi$ of the calibration images is defective
($\pi=0$: Table~\ref{tab:main}).}
\label{tab:contam}
\end{table}

\emph{A third benchmark (BTAD).} Table~\ref{tab:btad} applies the main protocol to BTAD, with fit
seeds 0--2.
\begin{itemize}
\item Every rule that flags anything exceeded the level in most cells. This includes EXCEED
($\ExRegViolLocalBtad$ of $\NumCellsLocalBtad$ local-detector cells) and the oracle threshold tuned
on test labels ($\OrRegViolLocalBtad$).
\item The dominance diagnostic $\bar e_{24}$ was at least $\DiagBtadMin$ (median
$\DiagBtadMedian$), far above one, so no guarantee applies.
\item Defective images score above the tuning maximum far beyond their annotated defects, and
$\BtadEmptyMasks$ of the $\BtadEmptyOf$ defective images of product $\BtadEmptyProduct$ have empty
masks.
\item Relative to these annotations, none of the nominal-calibrated rules that flag defects
controlled the localisation FDR. The diagnostic, computed from labelled defects, reveals this.
\end{itemize}

\begin{table}[h]
\centering
\footnotesize
\setlength{\tabcolsep}{3pt}
% generated by paper/build_evidence.py -- do not edit
\begin{tabular}{lcccccc}
\toprule
detector & EXCEED & EXCEED-R & Hybrid & MaxThr & pooled BH & pooled BY \\
\midrule
PatchCore & 3/9\,(.69) & 3/9\,(.68) & 4/9\,(.78) & 6/9\,(.80) & 3/9\,(.85) & 3/9\,(.78) \\
DINOv2 & 9/9\,(.74) & 9/9\,(.74) & 9/9\,(.80) & 9/9\,(.83) & 9/9\,(.91) & 8/9\,(.83) \\
PaDiM & 9/9\,(.61) & 9/9\,(.55) & 9/9\,(.74) & 9/9\,(.77) & 9/9\,(.87) & 9/9\,(.75) \\
\bottomrule
\end{tabular}

\caption{BTAD, fit seeds 0--2: significant region-level FDR violations / cells at $\alpha=0.1$,
with mean detection in parentheses.}
\label{tab:btad}
\end{table}

\paragraph{Per-category results.}
Table~\ref{tab:percat} lists, for fit seed 0 and $\alpha=0.1$, EXCEED's region-level FDR (with
standard error over test images), buffered pixel FDR ($r=24$), nominal false-alarm rate and
defect-level detection rate. It also gives the dominance diagnostic, and the region-level FDR and
detection of MaxThr and pooled BH. An asterisk marks a significant violation.

{\footnotesize
\setlength{\tabcolsep}{2.2pt}

\begin{table*}[t]
\centering
\scriptsize
\setlength{\tabcolsep}{3pt}
\renewcommand{\arraystretch}{1.05}
\caption{Per-category results at $\alpha=0.1$ (fit seed 0) for VisA with PatchCore. $^*$ marks a significant violation. Standard errors of every metric are in the supplementary result records.}
\label{tab:percat}
\resizebox{\textwidth}{!}{%
\begin{tabular}{lllcccccccccc}
\toprule
& & & \multicolumn{4}{c}{EXCEED} & diag. & \multicolumn{2}{c}{MaxThr} & \multicolumn{2}{c}{pooled BH} \\
\cmidrule(lr){4-7}\cmidrule(lr){9-10}\cmidrule(lr){11-12}
data & detector & category & reg.\ FDR & buf.\ FDR & FA & det. & $r{=}24$ & reg.\ FDR & det. & reg.\ FDR & det. & oracle det. \\
\midrule
VisA & PatchCore & candle & 0.020$\pm$0.014 & 0.023 & 0.005 & 0.57 & 4.15 & 0.147$^*$ & 0.81 & 0.245$^*$ & 0.79 & 0.58 \\
VisA & PatchCore & capsules & 0.000$\pm$0.000 & 0.000 & 0.013 & 0.20 & 0.02 & 0.060 & 0.24 & 0.033 & 0.23 & 0.25 \\
VisA & PatchCore & cashew & 0.025$\pm$0.013 & 0.008 & 0.010 & 0.35 & 1.21 & 0.115 & 0.62 & 0.100 & 0.68 & 0.34 \\
VisA & PatchCore & chewinggum & 0.042$\pm$0.014 & 0.064 & 0.020 & 0.71 & 10.32 & 0.092 & 0.77 & 0.200$^*$ & 0.81 & 0.12 \\
VisA & PatchCore & fryum & 0.063$\pm$0.019 & 0.063 & 0.024 & 0.28 & 5.70 & 0.173$^*$ & 0.41 & 0.122 & 0.48 & 0.37 \\
VisA & PatchCore & macaroni1 & 0.010$\pm$0.010 & 0.010 & 0.007 & 0.08 & 2.07 & 0.307$^*$ & 0.35 & 0.114 & 0.26 & 0.14 \\
VisA & PatchCore & macaroni2 & 0.000$\pm$0.000 & 0.000 & 0.009 & 0.00 & 0.00 & 0.039 & 0.02 & 0.000 & 0.00 & 0.22 \\
VisA & PatchCore & pcb1 & 0.000$\pm$0.000 & 0.002 & 0.001 & 0.17 & 0.59 & 0.163$^*$ & 0.52 & 0.330$^*$ & 0.64 & 0.07 \\
VisA & PatchCore & pcb2 & 0.010$\pm$0.010 & 0.038 & 0.007 & 0.31 & 19.08 & 0.070 & 0.72 & 0.152$^*$ & 0.74 & 0.15 \\
VisA & PatchCore & pcb3 & 0.005$\pm$0.005 & 0.047 & 0.001 & 0.13 & 24.68 & 0.179$^*$ & 0.33 & 0.194$^*$ & 0.36 & 0.07 \\
VisA & PatchCore & pcb4 & 0.033$\pm$0.014 & 0.029 & 0.008 & 0.34 & 5.56 & 0.231$^*$ & 0.58 & 0.192$^*$ & 0.93 & 0.27 \\
VisA & PatchCore & pipe\_fryum & 0.023$\pm$0.010 & 0.042 & 0.006 & 0.37 & 3.93 & 0.050 & 0.73 & 0.071 & 0.68 & 0.29 \\
\bottomrule
\end{tabular}%
}
\end{table*}

\begin{table*}[t]
\centering
\scriptsize
\setlength{\tabcolsep}{3pt}
\renewcommand{\arraystretch}{1.05}
\caption{Per-category results at $\alpha=0.1$ (fit seed 0) for VisA with DINOv2. $^*$ marks a significant violation. Standard errors of every metric are in the supplementary result records.}
\label{tab:percat:visa:dinov2}
\resizebox{\textwidth}{!}{%
\begin{tabular}{lllcccccccccc}
\toprule
& & & \multicolumn{4}{c}{EXCEED} & diag. & \multicolumn{2}{c}{MaxThr} & \multicolumn{2}{c}{pooled BH} \\
\cmidrule(lr){4-7}\cmidrule(lr){9-10}\cmidrule(lr){11-12}
data & detector & category & reg.\ FDR & buf.\ FDR & FA & det. & $r{=}24$ & reg.\ FDR & det. & reg.\ FDR & det. & oracle det. \\
\midrule
VisA & DINOv2 & candle & 0.010$\pm$0.010 & 0.010 & 0.005 & 0.52 & 0.69 & 0.178$^*$ & 0.76 & 0.351$^*$ & 0.78 & 0.67 \\
VisA & DINOv2 & capsules & 0.058$\pm$0.021 & 0.042 & 0.002 & 0.42 & 8.99 & 0.285$^*$ & 0.77 & 0.385$^*$ & 0.69 & 0.58 \\
VisA & DINOv2 & cashew & 0.057$\pm$0.018 & 0.018 & 0.008 & 0.36 & 2.26 & 0.200$^*$ & 0.63 & 0.287$^*$ & 0.62 & 0.69 \\
VisA & DINOv2 & chewinggum & 0.121$\pm$0.025 & 0.053 & 0.029 & 0.83 & 8.26 & 0.268$^*$ & 0.90 & 0.605$^*$ & 0.95 & 0.14 \\
VisA & DINOv2 & fryum & 0.020$\pm$0.014 & 0.013 & 0.000 & 0.21 & 2.45 & 0.150$^*$ & 0.49 & 0.304$^*$ & 0.50 & 0.74 \\
VisA & DINOv2 & macaroni1 & 0.017$\pm$0.011 & 0.004 & 0.003 & 0.14 & 0.18 & 0.160$^*$ & 0.58 & 0.107 & 0.47 & 0.35 \\
VisA & DINOv2 & macaroni2 & 0.020$\pm$0.014 & 0.020 & 0.024 & 0.20 & 0.90 & 0.077 & 0.45 & 0.026 & 0.31 & 0.37 \\
VisA & DINOv2 & pcb1 & 0.010$\pm$0.007 & 0.003 & 0.008 & 0.16 & 0.06 & 0.079 & 0.52 & 0.246$^*$ & 0.60 & 0.27 \\
VisA & DINOv2 & pcb2 & 0.020$\pm$0.014 & 0.010 & 0.013 & 0.21 & 0.87 & 0.105 & 0.58 & 0.161$^*$ & 0.59 & 0.55 \\
VisA & DINOv2 & pcb3 & 0.083$\pm$0.025 & 0.075 & 0.005 & 0.20 & 14.73 & 0.258$^*$ & 0.52 & 0.283$^*$ & 0.50 & 0.38 \\
VisA & DINOv2 & pcb4 & 0.010$\pm$0.010 & 0.000 & 0.007 & 0.09 & 0.00 & 0.141$^*$ & 0.29 & 0.245$^*$ & 0.30 & 0.45 \\
VisA & DINOv2 & pipe\_fryum & 0.073$\pm$0.019 & 0.050 & 0.019 & 0.63 & 2.57 & 0.155$^*$ & 0.81 & 0.258$^*$ & 0.77 & 0.83 \\
\bottomrule
\end{tabular}%
}
\end{table*}

\begin{table*}[t]
\centering
\scriptsize
\setlength{\tabcolsep}{3pt}
\renewcommand{\arraystretch}{1.05}
\caption{Per-category results at $\alpha=0.1$ (fit seed 0) for VisA with PaDiM. $^*$ marks a significant violation. Standard errors of every metric are in the supplementary result records.}
\label{tab:percat:visa:padim}
\resizebox{\textwidth}{!}{%
\begin{tabular}{lllcccccccccc}
\toprule
& & & \multicolumn{4}{c}{EXCEED} & diag. & \multicolumn{2}{c}{MaxThr} & \multicolumn{2}{c}{pooled BH} \\
\cmidrule(lr){4-7}\cmidrule(lr){9-10}\cmidrule(lr){11-12}
data & detector & category & reg.\ FDR & buf.\ FDR & FA & det. & $r{=}24$ & reg.\ FDR & det. & reg.\ FDR & det. & oracle det. \\
\midrule
VisA & PaDiM & candle & 0.035$\pm$0.018 & 0.034 & 0.016 & 0.04 & 1.24 & 0.146 & 0.26 & 0.291$^*$ & 0.57 & 0.42 \\
VisA & PaDiM & capsules & 0.060$\pm$0.024 & 0.060 & 0.015 & 0.00 & 2.61 & 0.212$^*$ & 0.02 & 0.151 & 0.03 & 0.18 \\
VisA & PaDiM & cashew & 0.042$\pm$0.016 & 0.048 & 0.017 & 0.09 & 1.43 & 0.121 & 0.33 & 0.116 & 0.20 & 0.51 \\
VisA & PaDiM & chewinggum & 0.049$\pm$0.018 & 0.038 & 0.007 & 0.27 & 5.55 & 0.154$^*$ & 0.52 & 0.369$^*$ & 0.65 & 0.23 \\
VisA & PaDiM & fryum & 0.059$\pm$0.021 & 0.050 & 0.029 & 0.06 & 2.69 & 0.152$^*$ & 0.11 & 0.150$^*$ & 0.15 & 0.30 \\
VisA & PaDiM & macaroni1 & 0.060$\pm$0.024 & 0.060 & 0.016 & 0.02 & 2.29 & 0.208$^*$ & 0.15 & 0.062 & 0.10 & 0.10 \\
VisA & PaDiM & macaroni2 & 0.010$\pm$0.010 & 0.010 & 0.012 & 0.00 & 0.61 & 0.186$^*$ & 0.00 & 0.068 & 0.02 & 0.11 \\
VisA & PaDiM & pcb1 & 0.058$\pm$0.023 & 0.060 & 0.012 & 0.04 & 8.94 & 0.165$^*$ & 0.20 & 0.113 & 0.17 & 0.32 \\
VisA & PaDiM & pcb2 & 0.078$\pm$0.026 & 0.076 & 0.015 & 0.06 & 14.29 & 0.185$^*$ & 0.34 & 0.083 & 0.16 & 0.54 \\
VisA & PaDiM & pcb3 & 0.040$\pm$0.020 & 0.029 & 0.001 & 0.02 & 11.08 & 0.103 & 0.11 & 0.103 & 0.09 & 0.14 \\
VisA & PaDiM & pcb4 & 0.084$\pm$0.024 & 0.066 & 0.011 & 0.04 & 10.24 & 0.254$^*$ & 0.32 & 0.123 & 0.40 & 0.31 \\
VisA & PaDiM & pipe\_fryum & 0.063$\pm$0.019 & 0.030 & 0.028 & 0.16 & 1.11 & 0.140 & 0.22 & 0.248$^*$ & 0.36 & 0.34 \\
\bottomrule
\end{tabular}%
}
\end{table*}

\begin{table*}[t]
\centering
\scriptsize
\setlength{\tabcolsep}{3pt}
\renewcommand{\arraystretch}{1.05}
\caption{Per-category results at $\alpha=0.1$ (fit seed 0) for MVTec AD with PatchCore. $^*$ marks a significant violation. Standard errors of every metric are in the supplementary result records.}
\label{tab:percat:mvtec:patchcore}
\resizebox{\textwidth}{!}{%
\begin{tabular}{lllcccccccccc}
\toprule
& & & \multicolumn{4}{c}{EXCEED} & diag. & \multicolumn{2}{c}{MaxThr} & \multicolumn{2}{c}{pooled BH} \\
\cmidrule(lr){4-7}\cmidrule(lr){9-10}\cmidrule(lr){11-12}
data & detector & category & reg.\ FDR & buf.\ FDR & FA & det. & $r{=}24$ & reg.\ FDR & det. & reg.\ FDR & det. & oracle det. \\
\midrule
MVTec AD & PatchCore & bottle & 0.082$\pm$0.024 & 0.061 & 0.015 & 0.97 & 4.48 & 0.130 & 0.98 & 0.234$^*$ & 1.00 & 0.93 \\
MVTec AD & PatchCore & cable & 0.009$\pm$0.006 & 0.000 & 0.000 & 0.66 & 0.05 & 0.045 & 0.88 & 0.268$^*$ & 0.95 & 0.84 \\
MVTec AD & PatchCore & capsule & 0.107$\pm$0.021 & 0.077 & 0.041 & 0.54 & 2.36 & 0.180$^*$ & 0.80 & 0.220$^*$ & 0.68 & 0.50 \\
MVTec AD & PatchCore & carpet & 0.082$\pm$0.021 & 0.162$^*$ & 0.024 & 0.96 & 11.32 & 0.087 & 0.97 & 0.398$^*$ & 0.98 & 0.83 \\
MVTec AD & PatchCore & grid & 0.000$\pm$0.000 & 0.006 & 0.006 & 0.59 & 0.65 & 0.039 & 0.79 & 0.022 & 0.69 & 0.60 \\
MVTec AD & PatchCore & hazelnut & 0.007$\pm$0.007 & 0.005 & 0.007 & 0.70 & 0.77 & 0.019 & 0.77 & 0.038 & 0.84 & 0.71 \\
MVTec AD & PatchCore & leather & 0.029$\pm$0.013 & 0.474$^*$ & 0.008 & 1.00 & 49.16 & 0.335$^*$ & 1.00 & 0.563$^*$ & 1.00 & 0.69 \\
MVTec AD & PatchCore & metal\_nut & 0.031$\pm$0.014 & 0.015 & 0.021 & 0.92 & 0.81 & 0.043 & 0.97 & 0.143$^*$ & 0.97 & 0.95 \\
MVTec AD & PatchCore & pill & 0.000$\pm$0.000 & 0.000 & 0.000 & 0.34 & 0.00 & 0.069 & 0.83 & 0.113 & 0.81 & 0.84 \\
MVTec AD & PatchCore & screw & 0.019$\pm$0.010 & 0.017 & 0.024 & 0.20 & 0.70 & 0.185$^*$ & 0.62 & 0.029 & 0.27 & 0.44 \\
MVTec AD & PatchCore & tile & 0.000$\pm$0.000 & 0.044 & 0.012 & 0.93 & 4.35 & 0.042 & 0.97 & 0.499$^*$ & 0.98 & 0.84 \\
MVTec AD & PatchCore & toothbrush & 0.040$\pm$0.024 & 0.113 & 0.018 & 0.65 & 2.07 & 0.022 & 0.74 & 0.079 & 0.93 & 0.28 \\
MVTec AD & PatchCore & transistor & 0.037$\pm$0.021 & 0.027 & 0.020 & 0.99 & 1.41 & 0.095 & 1.00 & 0.237$^*$ & 1.00 & 1.00 \\
MVTec AD & PatchCore & wood & 0.014$\pm$0.010 & 0.042 & 0.007 & 0.89 & 4.08 & 0.099 & 0.99 & 0.221$^*$ & 0.99 & 0.72 \\
MVTec AD & PatchCore & zipper & 0.048$\pm$0.014 & 0.077 & 0.004 & 0.96 & 7.35 & 0.184$^*$ & 0.98 & 0.324$^*$ & 0.99 & 0.89 \\
\bottomrule
\end{tabular}%
}
\end{table*}

\begin{table*}[t]
\centering
\scriptsize
\setlength{\tabcolsep}{3pt}
\renewcommand{\arraystretch}{1.05}
\caption{Per-category results at $\alpha=0.1$ (fit seed 0) for MVTec AD with DINOv2. $^*$ marks a significant violation. Standard errors of every metric are in the supplementary result records.}
\label{tab:percat:mvtec:dinov2}
\resizebox{\textwidth}{!}{%
\begin{tabular}{lllcccccccccc}
\toprule
& & & \multicolumn{4}{c}{EXCEED} & diag. & \multicolumn{2}{c}{MaxThr} & \multicolumn{2}{c}{pooled BH} \\
\cmidrule(lr){4-7}\cmidrule(lr){9-10}\cmidrule(lr){11-12}
data & detector & category & reg.\ FDR & buf.\ FDR & FA & det. & $r{=}24$ & reg.\ FDR & det. & reg.\ FDR & det. & oracle det. \\
\midrule
MVTec AD & DINOv2 & bottle & 0.127$\pm$0.032 & 0.024 & 0.008 & 0.96 & 1.89 & 0.386$^*$ & 0.97 & 0.659$^*$ & 1.00 & 0.96 \\
MVTec AD & DINOv2 & cable & 0.000$\pm$0.000 & 0.000 & 0.000 & 0.49 & 0.00 & 0.191$^*$ & 0.87 & 0.646$^*$ & 0.89 & 0.80 \\
MVTec AD & DINOv2 & capsule & 0.192$\pm$0.026$^*$ & 0.091 & 0.024 & 0.85 & 5.88 & 0.281$^*$ & 0.90 & 0.658$^*$ & 0.98 & 0.74 \\
MVTec AD & DINOv2 & carpet & 0.318$\pm$0.038$^*$ & 0.136$^*$ & 0.030 & 0.96 & 4.60 & 0.224$^*$ & 1.00 & 0.417$^*$ & 0.98 & 0.94 \\
MVTec AD & DINOv2 & grid & 0.443$\pm$0.050$^*$ & 0.207$^*$ & 0.000 & 0.99 & 22.58 & 0.616$^*$ & 1.00 & 0.539$^*$ & 1.00 & 0.68 \\
MVTec AD & DINOv2 & hazelnut & 0.036$\pm$0.016 & 0.004 & 0.000 & 0.76 & 0.68 & 0.120 & 0.91 & 0.586$^*$ & 0.98 & 0.61 \\
MVTec AD & DINOv2 & leather & 0.401$\pm$0.037$^*$ & 0.314$^*$ & 0.010 & 1.00 & 27.58 & 0.737$^*$ & 1.00 & 0.188$^*$ & 1.00 & 0.76 \\
MVTec AD & DINOv2 & metal\_nut & 0.017$\pm$0.008 & 0.002 & 0.000 & 0.89 & 0.14 & 0.139 & 0.99 & 0.547$^*$ & 1.00 & 0.99 \\
MVTec AD & DINOv2 & pill & 0.000$\pm$0.000 & 0.000 & 0.000 & 0.29 & 0.00 & 0.160$^*$ & 0.95 & 0.539$^*$ & 0.94 & 0.98 \\
MVTec AD & DINOv2 & screw & 0.083$\pm$0.019 & 0.062 & 0.027 & 0.37 & 1.50 & 0.217$^*$ & 0.71 & 0.215$^*$ & 0.48 & 0.66 \\
MVTec AD & DINOv2 & tile & 0.347$\pm$0.045$^*$ & 0.078 & 0.008 & 0.98 & 7.78 & 0.633$^*$ & 1.00 & 0.417$^*$ & 1.00 & 0.95 \\
MVTec AD & DINOv2 & toothbrush & 0.433$\pm$0.043$^*$ & 0.099 & 0.000 & 1.00 & 2.14 & 0.293$^*$ & 0.99 & 0.668$^*$ & 1.00 & 0.92 \\
MVTec AD & DINOv2 & transistor & 0.054$\pm$0.030 & 0.026 & 0.000 & 0.64 & 2.68 & 0.093 & 0.94 & 0.479$^*$ & 0.97 & 1.00 \\
MVTec AD & DINOv2 & wood & 0.086$\pm$0.025 & 0.010 & 0.029 & 0.95 & 0.89 & 0.197$^*$ & 0.98 & 0.585$^*$ & 0.99 & 0.87 \\
MVTec AD & DINOv2 & zipper & 0.197$\pm$0.024$^*$ & 0.125 & 0.021 & 0.96 & 11.31 & 0.409$^*$ & 0.98 & 0.622$^*$ & 0.99 & 0.96 \\
\bottomrule
\end{tabular}%
}
\end{table*}

\begin{table*}[t]
\centering
\scriptsize
\setlength{\tabcolsep}{3pt}
\renewcommand{\arraystretch}{1.05}
\caption{Per-category results at $\alpha=0.1$ (fit seed 0) for MVTec AD with PaDiM. $^*$ marks a significant violation. Standard errors of every metric are in the supplementary result records.}
\label{tab:percat:mvtec:padim}
\resizebox{\textwidth}{!}{%
\begin{tabular}{lllcccccccccc}
\toprule
& & & \multicolumn{4}{c}{EXCEED} & diag. & \multicolumn{2}{c}{MaxThr} & \multicolumn{2}{c}{pooled BH} \\
\cmidrule(lr){4-7}\cmidrule(lr){9-10}\cmidrule(lr){11-12}
data & detector & category & reg.\ FDR & buf.\ FDR & FA & det. & $r{=}24$ & reg.\ FDR & det. & reg.\ FDR & det. & oracle det. \\
\midrule
MVTec AD & PaDiM & bottle & 0.029$\pm$0.018 & 0.009 & 0.005 & 0.87 & 0.69 & 0.087 & 0.97 & 0.493$^*$ & 1.00 & 0.97 \\
MVTec AD & PaDiM & cable & 0.016$\pm$0.012 & 0.000 & 0.000 & 0.11 & 0.01 & 0.059 & 0.31 & 0.103 & 0.43 & 0.98 \\
MVTec AD & PaDiM & capsule & 0.005$\pm$0.005 & 0.004 & 0.038 & 0.16 & 0.22 & 0.028 & 0.27 & 0.183$^*$ & 0.32 & 0.62 \\
MVTec AD & PaDiM & carpet & 0.011$\pm$0.008 & 0.001 & 0.024 & 0.85 & 0.09 & 0.082 & 0.93 & 0.674$^*$ & 0.96 & 0.91 \\
MVTec AD & PaDiM & grid & 0.000$\pm$0.000 & 0.000 & 0.033 & 0.25 & 0.00 & 0.019 & 0.30 & 0.059 & 0.34 & 0.57 \\
MVTec AD & PaDiM & hazelnut & 0.076$\pm$0.029 & 0.073 & 0.006 & 0.22 & 5.86 & 0.139 & 0.47 & 0.299$^*$ & 0.68 & 0.75 \\
MVTec AD & PaDiM & leather & 0.011$\pm$0.008 & 0.031 & 0.011 & 1.00 & 3.24 & 0.160$^*$ & 1.00 & 0.896$^*$ & 1.00 & 0.93 \\
MVTec AD & PaDiM & metal\_nut & 0.048$\pm$0.017 & 0.020 & 0.037 & 0.71 & 0.76 & 0.057 & 0.67 & 0.143 & 0.78 & 0.99 \\
MVTec AD & PaDiM & pill & 0.050$\pm$0.016 & 0.035 & 0.042 & 0.19 & 0.79 & 0.112 & 0.30 & 0.176$^*$ & 0.49 & 0.94 \\
MVTec AD & PaDiM & screw & 0.017$\pm$0.012 & 0.008 & 0.010 & 0.00 & 1.07 & 0.102 & 0.04 & 0.019 & 0.02 & 0.52 \\
MVTec AD & PaDiM & tile & 0.000$\pm$0.000 & 0.000 & 0.000 & 0.00 & 0.00 & 0.108 & 0.72 & 0.562$^*$ & 0.81 & 0.93 \\
MVTec AD & PaDiM & toothbrush & 0.192$\pm$0.047$^*$ & 0.042 & 0.035 & 0.80 & 0.95 & 0.085 & 0.64 & 0.492$^*$ & 0.91 & 0.78 \\
MVTec AD & PaDiM & transistor & 0.053$\pm$0.035 & 0.053 & 0.028 & 0.43 & 3.32 & 0.128 & 0.55 & 0.276$^*$ & 0.53 & 1.00 \\
MVTec AD & PaDiM & wood & 0.000$\pm$0.000 & 0.000 & 0.000 & 0.59 & 0.00 & 0.062 & 0.92 & 0.556$^*$ & 0.99 & 0.99 \\
MVTec AD & PaDiM & zipper & 0.032$\pm$0.012 & 0.019 & 0.016 & 0.38 & 1.53 & 0.085 & 0.53 & 0.372$^*$ & 0.79 & 0.97 \\
\bottomrule
\end{tabular}%
}
\end{table*}
}

\end{document}